\documentclass[11pt,a4paper]{article}
\usepackage[T1]{fontenc}
\usepackage[utf8]{inputenc}
\usepackage[english]{babel}
\usepackage[margin=27mm,top=23mm,bottom=24mm,footskip=12mm]{geometry}
\usepackage{amsmath}
\usepackage{newtxtext,newtxmath}
\usepackage{microtype}
\usepackage{graphicx}
\usepackage{array,booktabs}
\usepackage{enumitem}
\usepackage{changepage}
\usepackage{float,placeins}
\usepackage{caption}
\usepackage{titlesec}
\usepackage[numbers,sort&compress]{natbib}
\usepackage{xurl}
\usepackage{xcolor}
\definecolor{linkblue}{HTML}{184E72}
\usepackage[unicode,colorlinks=true,allcolors=linkblue,bookmarksnumbered=true]{hyperref}
\hypersetup{
  pdftitle={Late-Life Prediction of Turbofan Remaining Useful Life from Multisensor Records across Operating Regimes},
  pdfauthor={Sungsoo Kim, Sunghwan Park, Yujin Lee, Jaehyeon Park and Howoong Lee},
  pdfkeywords={turbofan engines; remaining useful life; late-life prediction; multisensor representation; predictive maintenance}
}

\graphicspath{{figures/}}
\newcolumntype{J}[1]{>{\raggedright\arraybackslash}p{#1}}
\newcolumntype{K}[1]{>{\raggedleft\arraybackslash}p{#1}}
\newenvironment{wideblock}{\begin{adjustwidth}{-9mm}{-9mm}}{\end{adjustwidth}}
\titleformat{\section}{\large\bfseries\raggedright}{\thesection}{.6em}{}
\titleformat{\subsection}{\normalsize\bfseries\raggedright}{\thesubsection}{.6em}{}
\titlespacing*{\section}{0pt}{2.8ex plus .6ex minus .3ex}{1.1ex}
\titlespacing*{\subsection}{0pt}{2.2ex plus .4ex minus .3ex}{.8ex}

\newcommand{\doi}[1]{\href{https://doi.org/#1}{doi:\nolinkurl{#1}}}

\title{Late-Life Prediction of Turbofan Remaining Useful Life from Multisensor Records across Operating Regimes}
\author{Sungsoo Kim\textsuperscript{1,\textdagger}, Sunghwan Park\textsuperscript{2,\textdagger}, Yujin Lee\textsuperscript{1}, Jaehyeon Park\textsuperscript{2} and Howoong Lee\textsuperscript{2,*}}
\date{}
\makeatletter
\renewcommand{\maketitle}{%
  \begingroup\centering
  {\fontsize{18.5}{22}\selectfont\bfseries\@title\par}
  \vspace{12pt}
  {\large\@author\par}
  \vspace{7pt}
  {\small
    \textsuperscript{1} KC FutureTech, Incheon 21330, Republic of Korea\par
    \textsuperscript{2} Division of Computer Engineering, Hoseo University, Asan 31499, Republic of Korea\par
    \vspace{4pt}
    \textsuperscript{\textdagger} These authors contributed equally to this work and share first authorship.\par
    \textsuperscript{*} Correspondence: \href{mailto:always14@hoseo.edu}{always14@hoseo.edu}\par}
  \endgroup}
\makeatother

\begin{document}
\maketitle

\begin{abstract}
\noindent Near the end of a turbofan's service life, overestimating its remaining useful life (RUL) can leave too little time for planned maintenance. Changes in operating load can mask signs of degradation in temperature and pressure readings. We align sensor readings across loads and use Terminal-Aware Projection of Engine Records (TAPER) to capture multisensor patterns and their recent changes. A single predictor combines this representation with degradation history. We evaluated this pipeline on the Commercial Modular Aero-Propulsion System Simulation (C-MAPSS) benchmarks and the new~C-MAPSS (N-CMAPSS) dataset. We used each test run's reference endpoint to identify the last 10\% of life after generating the forecasts. In that interval, the TAPER pipeline reduced mean absolute error (MAE) at matched test observations by 47.5\% on C-MAPSS FD002, 69.2\% on FD004, and 53.6\% on N-CMAPSS relative to the best-performing uncalibrated baseline on each benchmark. Lower mean overprediction accounted for most of these reductions. On N-CMAPSS, however, early-life MAE exceeded that of the prior methods by 16.8–33.0\%, and overall MAE was 5.7\% higher than the lowest overall MAE among them.
\par\smallskip
\noindent\textbf{Featured Application}\quad Maintenance planners could use estimates of remaining cycles or flights to identify turbofan engines that may need inspection before their next scheduled service.
\end{abstract}

\section{Introduction}\label{sec:1}

Turbofan remaining useful life (RUL) forecasts support maintenance scheduling~\cite{ref19,ref20,ref21}. As the engine approaches the end of service, operators have less time to collect another observation or revise a maintenance plan. An overestimate of a few cycles can then place maintenance beyond the engine's remaining operating time~\cite{ref22}.

\begin{figure}[!t]
\begin{wideblock}
\centering
\includegraphics[width=\linewidth]{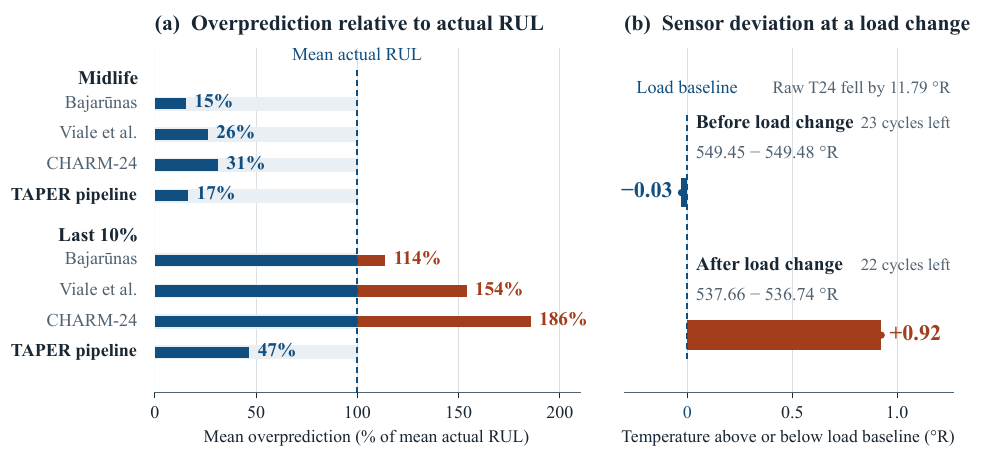}
\end{wideblock}
\caption{Late-life overprediction and sensor response to a load change. (\textbf{a}) Mean positive part of predicted minus actual remaining useful life (RUL) as a percentage of mean actual RUL at midlife and in the last 10\% of life. The proposed pipeline and three prior methods are scored on the same 34 test paths from the new Commercial Modular Aero-Propulsion System Simulation dataset (N-CMAPSS), with equal path weights and no common forecast cap. (\textbf{b}) Low-pressure compressor outlet temperature (T24) relative to the load-specific reference before and after a load change on FD004 test engine 1. Temperatures are in degrees Rankine, with \(1~{}^{\circ}\mathrm{R}=5/9~\mathrm{K}\).\label{fig:motivation}}
\end{figure}

To see how the timing changes the consequence of an error, consider the 34 test paths from the new Commercial Modular Aero-Propulsion System Simulation dataset (N-CMAPSS) in Figure~\ref{fig:motivation}a. Their mean actual RUL fell from 22.96 flights at midlife to 3.56 flights in the last 10\% of life. For Bajarūnas~\cite{ref4}, the method of Viale et al.~\cite{ref8}, and CHARM-24~\cite{ref50}, mean overprediction was 15–31\% of mean actual RUL at midlife and 114–186\% in the last 10\%. CHARM-24's mean overprediction fell from 7.20 to 6.60 flights, while actual RUL fell by 19.40 flights.

To improve forecasts in this interval, the predictor must interpret measurements taken under changing operating conditions. Temperature and pressure respond to both load and degradation~\cite{ref14,ref15}. In Figure~\ref{fig:motivation}b, the low-pressure compressor outlet temperature (T24) of an FD004 engine fell by 6.55~K (11.79~\textdegree{}R) between two cycles at different loads. Over the same transition, its deviation from the temperature expected at each load rose from \ensuremath{-}0.017~K to +0.511~K (\ensuremath{-}0.03~\textdegree{}R to +0.92~\textdegree{}R). The load-specific reference reveals a change that is obscured by the raw temperature.

The late-life overestimates in Figure~\ref{fig:motivation}a arise in forecasts from methods that already use operating conditions in several ways. Wen et al.~\cite{ref11} estimate expected sensor responses from healthy observations, de Pater and Mitici~\cite{ref40} compare condition-aware health index trajectories, and Su et al.~\cite{ref50} retrieve earlier flights under similar conditions. Bajarūnas et al.~\cite{ref4} supply sensor readings, operating conditions, and a health index to a regressor. A degradation score tracks overall progression. Engines with similar scores can still show different changes across sensors, as illustrated by two N-CMAPSS paths in Section~\ref{sec:3.3}. Can one predictor reduce RUL error in the last 10\% of life by combining load-aligned multisensor patterns with degradation history?

In response, we first normalize sensor readings by load and align deviations using nearby observations from the same training engine. From the aligned records, we track the level and recent changes of a scalar degradation score. Terminal-Aware Projection of Engine Records (TAPER) also describes the current multisensor state and recent changes using projections fitted on training data, including observations near the training endpoints. A single predictor combines the two inputs to estimate the remaining cycles or flights using only observations available at the time of prediction.

We compare forecasts from the complete pipeline with prior methods at matched test observations on the Commercial Modular Aero-Propulsion System Simulation (C-MAPSS) and N-CMAPSS benchmarks. In the last 10\% of each engine's life, the pipeline reduces mean absolute error (MAE) by 47.5–69.2\% relative to the uncalibrated reproduction of Bajarūnas et al. (Section~\ref{sec:5.1}). On the N-CMAPSS benchmark, the pipeline’s mean overprediction in the last 10\% was 47\% of mean actual RUL (Figure~\ref{fig:motivation}a). To test what the multisensor representation contributes, we compare it with whole-life principal component analysis (PCA) while keeping the degradation history and predictor architecture fixed. We also examine whether the late-life gains extend to earlier life stages.

\noindent\textbf{Contributions}

\begin{itemize}[leftmargin=1.6em, itemsep=.25em, topsep=.25em]
\item We develop a late-life RUL pipeline that aligns sensor readings across loads and combines TAPER multisensor coordinates with degradation history in one predictor for each training split.
\item We compare complete prediction procedures at matched observations on three benchmarks, measuring late-life MAE, root mean squared error (RMSE), and overprediction.
\item We evaluate the effects of the sensor representation and component removal within the pipeline, and assess accuracy across life stages and late-life cutoffs.
\end{itemize}

\section{Related Work}\label{sec:2}

\subsection{Late-life RUL evaluation}\label{sec:2.1}

Errors near the end of life matter in terms of both their size and their direction. Prognostics studies examine how to represent health and how to validate estimates under changing conditions~\cite{ref16,ref17,ref18}. Prognostic horizon and related metrics identify when forecasts enter and stay within an acceptable error band~\cite{ref23,ref24}. In aircraft engine benchmarks, asymmetric penalties give greater weight to overprediction~\cite{ref25,ref26}, and change-point methods account for degradation stages in training targets~\cite{ref29}. We evaluate MAE and overprediction in the last 10\% of each engine's life and examine accuracy separately at earlier stages.

\subsection{Load-dependent sensor measurements}\label{sec:2.2}

Condition-dependent references help distinguish sensor changes associated with load from those associated with degradation. Sensor selection and model-based estimates of component health provide additional information about engine performance~\cite{ref33,ref38}. Wen et al.~\cite{ref11} estimate expected sensor responses from healthy observations and use adversarial learning to reduce the remaining operating-condition information. Han and Liang~\cite{ref39} use deviations from a condition-dependent reference to estimate maintenance timing.

To relate residuals across operating conditions after normalization~\cite{ref34,ref35}, prior transfer methods align features from corresponding operating phases across flight classes~\cite{ref36}. We fit affine maps to nearby observations of the same training engine at different loads (Section~\ref{sec:3.2}). This pairs measurements at comparable points in an engine's history and lets new observations be expressed in common coordinates.

\subsection{Health indices and sensor representations}\label{sec:2.3}

Health index histories describe how engines have progressed even when their current readings are similar. Wang et al.~\cite{ref3} fit load-specific health indices and estimate RUL from similar degradation trajectories. De Pater and Mitici~\cite{ref40} compare trajectories from an operating-condition-aware autoencoder with reference trajectories. Related methods account for initial health~\cite{ref41}, weight recent states~\cite{ref42}, and match histories of different lengths~\cite{ref43}. CHARM retrieves condition-matched sensor segments from earlier flights of the same engine and uses local regression to estimate sensor levels and rates~\cite{ref50}. Its benefit varies across remaining-life ranges. We use the level and changes of a degradation score as predictor inputs and evaluate the forecasts separately by life stage.

Multisensor inputs can supplement a scalar health index. Bajarūnas et al.~\cite{ref4} supply the sensor readings, operating variables, elapsed count, and a health index to a regressor. Other methods weight trajectory-based forecasts by inferred fault modes~\cite{ref13}, model the sensor and time axes separately~\cite{ref5,ref47}, use sensor graphs~\cite{ref46}, or incorporate thermodynamic relationships and load-dependent changes~\cite{ref45,ref37}. Sensor histories have also been represented with convolutional and recurrent networks~\cite{ref6,ref7,ref9}, signal decomposition~\cite{ref51,ref44}, forecasts of performance indicators~\cite{ref49}, and principal component analysis (PCA) of statistical features~\cite{ref48}.

The observations used to fit a representation determine which sensor patterns it retains. Zhang et al.~\cite{ref52} use initial and failure observations to construct a health index and model its trajectory with functional PCA. TAPER learns separate axes from sensor levels and lagged changes observed near the training endpoints, and retains a projection learned across service life. The RUL predictor receives these sensor coordinates together with the degradation score history (Sections~\ref{sec:3.3}–\ref{sec:3.5}).

\subsection{Sequential RUL prediction}\label{sec:2.4}

Successive RUL forecasts can imply different end times for the same engine. Viale et al.~\cite{ref8} smooth predictions across flights, and Cheng et al.~\cite{ref10} combine forecasts to estimate an engine's endpoint. Other approaches characterize forecast uncertainty~\cite{ref27} or account for short RUL and the direction of error in prediction intervals~\cite{ref12,ref28}. For the trajectory-based predictor, we use discrepancies between successive end-time estimates to correct the current point forecast (Section~\ref{sec:3.5}).

\section{Materials and Methods}\label{sec:3}

\subsection{Prediction task and overview}\label{sec:3.1}

\begin{figure}[!t]
\begin{wideblock}
\centering
\includegraphics[width=\linewidth]{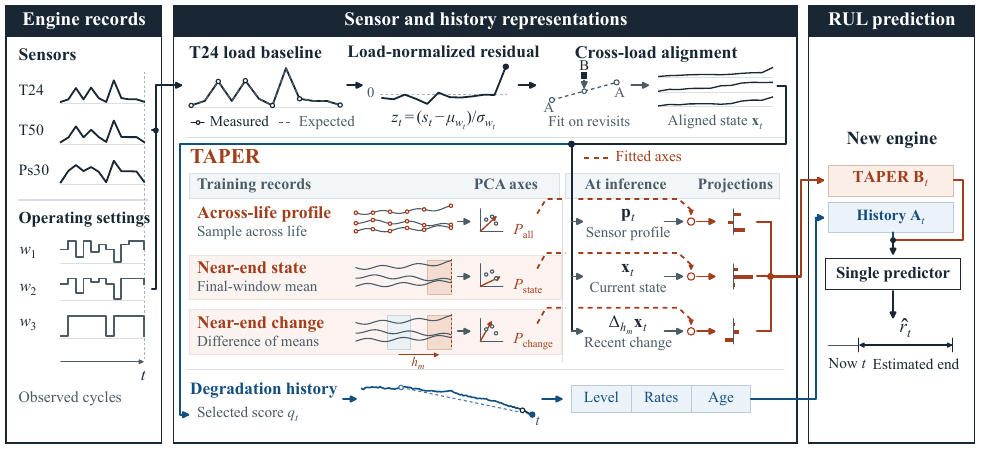}
\end{wideblock}
\caption{RUL prediction pipeline. Load-specific normalization and cross-load alignment supply the sensor record for two inputs, Terminal-Aware Projection of Engine Records (TAPER) coordinates and degradation score history. TAPER applies whole-life, terminal-state, and terminal-change axes fitted on training engines, as indicated by the dashed rust arrows. One predictor combines both inputs to estimate RUL. The example traces are from FD004 test engine 1.\label{fig:framework}}
\end{figure}

At cycle or flight \(t\), the pipeline estimates RUL from the sensor readings, operating conditions, and elapsed count observed through \(t\) (Figure~\ref{fig:framework}). Load normalization and alignment produce a common sensor state. TAPER coordinates \(B_t\) describe the current multisensor state and recent changes. Degradation history \(A_t\) summarizes the level and recent changes of a scalar score. The selected predictor uses both inputs. For each training split, internal validation selects the degradation score and its associated predictor (Section~\ref{sec:3.5}).

The target for engine \(i\) is \(r_{it}=T_i-t\), where \(T_i\) is the run endpoint. C-MAPSS RUL is measured in cycles and the supplied test record can stop before \(T_i\). N-CMAPSS RUL is the number of flights remaining until the record ends. Training endpoints are used to learn the sensor projections and degradation scores. For test engines, the reference endpoints determine the targets and life stages used in scoring.

\subsection{Load normalization and alignment}\label{sec:3.2}

To account for changes in load, we express each sensor reading as a deviation from the response expected under the current operating conditions. We group the standardized operating variables of the training engines by \(k\)-means. For each sensor and cluster, ridge regression estimates the response from linear, squared, and interaction terms of the operating variables. We assign each observation to the nearest cluster in Euclidean distance. For sensor \(j\) in cluster \(k\), we use
\begin{equation}\label{eq:1}
z_{tj}=\frac{s_{tj}-\hat\mu_{kj}(\mathbf w_t)}{\hat\sigma_{kj}},
\end{equation}

where \(\hat\mu_{kj}\) is the estimated response at operating conditions \(\mathbf w_t\) and \(\hat\sigma_{kj}\) is the training residual standard deviation. Within each flight, we average normalized readings by cluster.

To put the normalized readings in common coordinates, we fit affine maps from nearby observations of the same training engine at different loads. We interpolate between the closest bracketing observations in a reference cluster to form training pairs, or pair the cluster means when both loads occur within the same flight. At inference, each observed cluster contributes its mapped readings to each reference cluster. We average by source sample count, concatenate the resulting vectors, and smooth them using current and past observations. Training standardization of the smoothed vector gives the sensor state \(\mathbf{x}_t\). Appendix~\ref{sec:A.1} specifies the pairing and mapping rules.

\subsection{TAPER sensor projections}\label{sec:3.3}

\begin{figure}[!t]
\begin{wideblock}
\centering
\includegraphics[width=\linewidth]{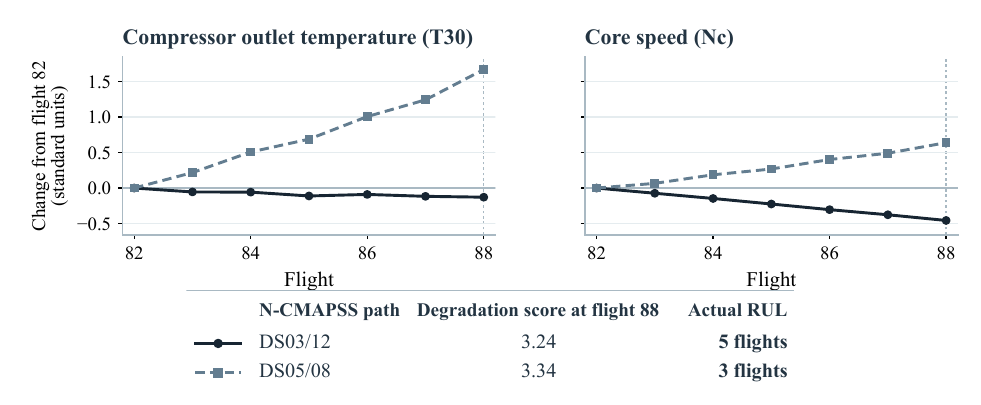}
\end{wideblock}
\caption{Load-adjusted sensor changes on two N-CMAPSS test paths with similar degradation scores. High-pressure compressor outlet temperature (T30) and core speed (Nc) are shown as standardized changes from flight 82. The table gives each path's degradation score and actual RUL at flight 88.\label{fig:observations}}
\end{figure}

Similar current degradation scores can accompany different sensor changes. In Figure~\ref{fig:observations}, two N-CMAPSS paths have similar current scores at flight 88, with five and three flights remaining. Between flights 82 and 88, the load-adjusted high-pressure compressor outlet temperature (T30) and core speed (Nc) decreased on path DS03/12 and increased on path DS05/08.

To retain current sensor levels and their recent changes, TAPER uses separate state and change projections alongside a whole-life projection. The whole-life profile combines the mean \(\bar{\mathbf x}_0\) over the available initial window, the current state \(\mathbf{x}_t\), and changes from the initial and a recent state. For a lag \(h\), \(\Delta_h\mathbf{x}_t\) is the current state minus the state \(h\) observations earlier, using the first observation if necessary. With state dimension \(d\) and \(N_a(\mathbf v)=\mathbf v/\sqrt{a+\|\mathbf v\|^2}\), the profile is
\begin{equation}\label{eq:2}
\mathbf p_t=
[\bar{\mathbf x}_0,\ \mathbf x_t,\
  N_d(\mathbf x_t-\bar{\mathbf x}_0),\
  N_{d/4}(\Delta_{h_s}\mathbf x_t)].
\end{equation}

The whole-life axes describe variation across the training records. To represent patterns specific to the end of a run, we also fit axes to states and changes observed near the training endpoints. We fit the projections by principal component analysis, using profiles sampled across the training records for the 12 whole-life axes. For each training engine, we form a state sample by averaging its final \(m\) states and a change sample by averaging \(\Delta_{h_m}\mathbf{x}_t\) over that same window. Each sample set supplies four axes. At prediction time, the fitted axes project the available whole-life profile, current state, and recent change.
\begin{equation}\label{eq:3}
B_t=\big[
P_{\mathrm{all}}(\mathbf p_t),\
P_{\mathrm{state}}(\mathbf x_t),\
P_{\mathrm{change}}(\Delta_{h_m}\mathbf x_t)
\big].
\end{equation}

Appendix~\ref{sec:A.2} gives the sampling, centering, and window lengths.

\subsection{Degradation history}\label{sec:3.4}

The degradation history describes the level and rate of progression on a common scale. We compute a scalar degradation score \(q_t\) from the aligned sensor state and calibrate its scale using the training records. The endpoint-based score relates sensor features to the remaining operating count. The trajectory-based score fits how the scalar score approaches zero as an engine nears its endpoint. The current score provides a starting value for the RUL prediction.

For the endpoint-based score, we derive principal component coordinates and local centers from training sensor states at and before their endpoints. The feature vector \(\boldsymbol\phi_t\) combines the current state \(\mathbf{x}_t\), Gaussian radial basis responses, and center-relative coordinates weighted by those responses. We fit the score axis to predict how many operating cycles or flights separate a training observation from its own endpoint. The mean training endpoint centers the score and the mean near-end decrease sets its scale (Appendix~\ref{sec:A.2}).

To allow the score to change more rapidly as the endpoint approaches, we fit its training trajectory to \(1-\exp(-r/\kappa_i)\), where \(r\) is the recorded remaining count and \(\kappa_i\) is the time constant for engine \(i\). We fit \(\kappa_i\) to each training engine's current score trajectory and update the score axis to reduce deviations from the fitted curve and endpoint variance. The full eligible record and its final 10\% each receive half the weight. The features include the aligned sensor state, its interactions with change directions from the initial state, and radial basis responses to local centers. Prediction uses the fitted axis and the available record.

\begin{figure}[!t]
\begin{wideblock}
\centering
\includegraphics[width=\linewidth]{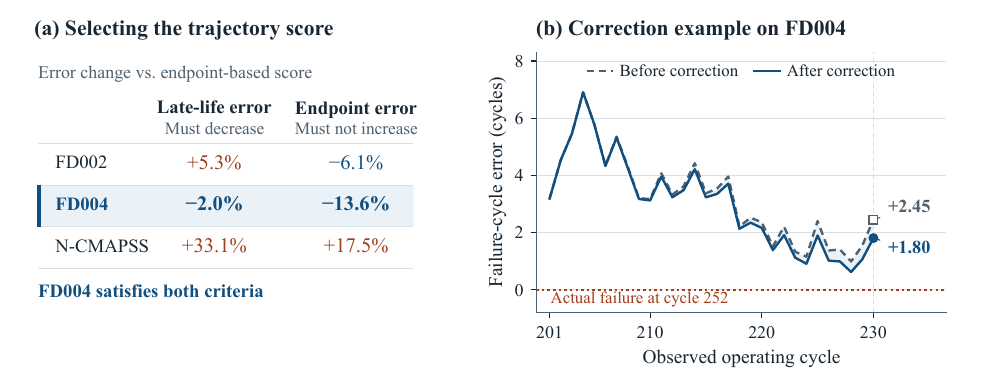}
\end{wideblock}
\caption{Degradation score selection and end-time correction. (\textbf{a}) Changes in late-life and endpoint score errors relative to the endpoint-based score on held-out training engines. The trajectory-based score is selected when late-life error decreases and endpoint error stays equal or decreases. (\textbf{b}) Predicted minus actual failure cycle with and without correction over the last 30 observations of FD004 test engine 1, for one fit.\label{fig:selection}}
\end{figure}

From either score, we form the history \(A_t\) using the score level and rates of change. For a lag of \(h\), we use \(t'=\max\{\tau:\tau\leq t-h\}\) or the first observation if none satisfies the lag.
\begin{equation}\label{eq:4}
v_h(t)=\frac{q_{t'}-q_t}{\max(1,t-t')}.
\end{equation}

Under this definition, positive \(v_h(t)\) denotes a decrease since the reference observation. The nine entries in \(A_t\) are the current score, mean initial score over the available portion of the window in Appendix~\ref{sec:A.2}, their difference, the rates at four lags, and the linear and logarithmic elapsed counts. The 20 entries in \(B_t\) supply the sensor coordinates. Appendix~\ref{sec:A.2} gives the lags and score scaling. Appendix~\ref{sec:E} compares past degradation scores with rates of change over the same history.

\subsection{Predictor selection and RUL estimation}\label{sec:3.5}

To select the score and predictor, we compare two score errors on held-out training engines (Figure~\ref{fig:selection}a). The errors measure deviation from actual RUL in late life, \(|q_t-r_{it}|\), and deviation from zero at the endpoint, \(|q_{T_i}|\). We select the trajectory-based predictor if its score lowers late-life error without increasing endpoint error. Otherwise, we use a multilayer perceptron (MLP) with the endpoint-based score. FD004 was the only dataset to meet both criteria on its benchmark training split. Appendix~\ref{sec:F.1} describes the folds and comparison.

Given the selected score, the predictor uses \(B_t\) and \(A_t\) to estimate RUL in cycles or flights. The endpoint-based MLP adds a learned adjustment to the current score. The trajectory-based predictor also estimates how long it takes to traverse different parts of the score range. For example, it compares the estimated traversal time between a past score and the current score with the time that actually elapsed. The regressor uses the timing information and the estimated time to the endpoint to adjust the score. Both predictors constrain RUL to nonnegative values. Appendix~\ref{sec:A.3} specifies these calculations.

To balance life-stage coverage, we sample observations with weights inversely proportional to the size of their engine and life-stage group. Both predictors use Smooth L1 loss with greater weight on shorter RUL. The trajectory-based predictor also uses an auxiliary loss with each training engine's final score as the endpoint target (Appendix~\ref{sec:A.3}).

For a fixed endpoint, each elapsed cycle or flight reduces the actual remaining count by one. Successive RUL forecasts for the same engine can nevertheless imply different end times. The trajectory-based predictor uses discrepancies between these estimates to correct the initial RUL forecast \(u_t\). For FD004 engine 1, the uncorrected end-time estimates vary across its last 30 available cycles, and the correction reduces the overestimate at the final observation from 2.45 to 1.80 cycles (Figure~\ref{fig:selection}b).

To estimate the correction from the available record, we compute the predicted endpoint \(\widetilde T_t=t+u_t\) and remaining fraction \(\hat p_t=u_t/\max(1,t+u_t)\). We compare the current endpoint estimate with exponentially smoothed estimates from earlier observations of the same engine and divide the differences by the local error scale. A robust regression relates these differences to normalized signed RUL error, with coefficients that vary with the predicted remaining fraction. We fit the regression to out-of-fold predictions from training engines. At prediction time, we bound and rescale the estimated error before subtracting it from \(u_t\) to obtain \(c_t\) (Appendix~\ref{sec:A.4}).
\begin{equation}\label{eq:5}
\hat r_t=\max\{0,u_t+\omega_t(c_t-u_t)\},\qquad
\omega_t=\operatorname{clip}\big((0.20-\hat p_t)/0.10,\,0,\,1\big).
\end{equation}

To concentrate the correction near the target last 10\% of life, we give it full weight at or below 10\% predicted life remaining. The weight decreases linearly to zero at 20\%. Evaluation assigns the last 10\% using actual remaining life (Section~\ref{sec:4.3}).

\section{Experimental Design}\label{sec:4}

\subsection{Data and test splits}\label{sec:4.1}

We use C-MAPSS FD002 and FD004 to test multiple operating conditions and degradation modes~\cite{ref1}, and N-CMAPSS to test varying conditions within flights~\cite{ref2}. The C-MAPSS benchmarks contribute one final observation per test engine. The N-CMAPSS benchmark contributes multiple flight endpoints from 34 distinct test paths after removing duplicates and overlaps. For auxiliary evaluations, we hold out engines or paths from the benchmark training data and refit on the remainder (Table~\ref{tab:cohorts} and Appendix~\ref{sec:B.1}).

\begin{table}[!htb]
\caption{Training and test cohorts and evaluation points by life stage. N-CMAPSS counts distinct degradation paths. Auxiliary cohorts come from the benchmark training splits.\label{tab:cohorts}}
\begin{wideblock}
\centering\fontsize{9.5}{11.5}\selectfont
\setlength{\tabcolsep}{0pt}\renewcommand{\arraystretch}{1.20}
\begin{tabular}{J{0.173\linewidth}K{0.190\linewidth}K{0.089\linewidth}K{0.089\linewidth}K{0.113\linewidth}K{0.113\linewidth}K{0.118\linewidth}K{0.115\linewidth}}
\toprule
 &  & \multicolumn{2}{c}{\textbf{Engines or paths}} & \multicolumn{4}{c}{\textbf{Evaluation points}} \\
\cmidrule(lr){3-4}\cmidrule(lr){5-8}
\textbf{Dataset} & \textbf{Test split} & \textbf{Train} & \textbf{Test} & \textbf{Early life} & \textbf{Midlife} & \textbf{Last 10\%} & \textbf{Overall} \\
\midrule
FD002 & Benchmark & 260 & 259 & 88 & 117 & 54 & 259 \\
FD002 & Auxiliary evaluation & 208 & 52 & 5,274 & 4,468 & 1,143 & 10,885 \\
\addlinespace[.34em]
FD004 & Benchmark & 249 & 248 & 75 & 124 & 49 & 248 \\
FD004 & Auxiliary evaluation & 199 & 50 & 6,106 & 5,121 & 1,308 & 12,535 \\
\addlinespace[.34em]
N-CMAPSS & Benchmark & 56 & 34 & 1,099 & 1,043 & 276 & 2,418 \\
N-CMAPSS & Auxiliary evaluation & 42 & 14 & 480 & 450 & 120 & 1,050 \\
\bottomrule
\end{tabular}
\end{wideblock}
\end{table}

\subsection{Comparison design}\label{sec:4.2}

The main comparison tests the complete forecasting pipeline against prior methods (Table~\ref{tab:benchmark}). All methods use the same training split and are scored at the same test observations against uncapped RUL targets. Each method retains its own training and forecast rules, with no added common cap on forecasts. Appendix~\ref{sec:C} describes the implementations and alternative scoring rules.

To measure the role of the sensor representation, we compare TAPER with 20 whole-life PCA coordinates under the same preprocessing, score history, predictor architecture, and training settings (Table~\ref{tab:representations}). Each representation has its own refitted predictor and, where applicable, its own refitted end-time correction. To assess individual FD004 components, we remove alignment, remove sensor coordinates, or disable end-time correction (Table~\ref{tab:ablation} and Appendix~\ref{sec:B.2}).

\subsection{Life stages and metrics}\label{sec:4.3}

The primary outcome is MAE in the last 10\% of each engine's run. We assign life stages after forecasting, using the simulated run endpoint for C-MAPSS and the last recorded flight for N-CMAPSS (Appendix~\ref{sec:B.1}). Remaining fractions above 10\% and up to 50\% define midlife, and larger fractions define early life. We weight engines equally, averaging multiple observations within each engine, and use paired engine-level bootstrap intervals for mean MAE differences (Appendix~\ref{sec:B.3}).

We also report RMSE and overprediction, including forecasts more than ten cycles or flights above reference RUL (Figure~\ref{fig:exceedance}). We score the same forecasts by life stage and at 5\%, 10\%, 15\%, and 20\% late-life cutoffs (Section~\ref{sec:5.4}).

The experimental environment included Python 3.12.14, PyTorch 2.9.1, NumPy 2.3.3, pandas 2.3.3, and SciPy 1.16.2. OpenAI Codex (GPT-6 family) assisted the authors in aggregating and interpreting saved predictions, preparing conceptual figures, and writing data visualization code.

\section{Results}\label{sec:5}

\subsection{Late-life benchmark comparison}\label{sec:5.1}

The TAPER pipeline achieved the lowest late-life MAE and RMSE at matched observations on all three benchmarks (Table~\ref{tab:benchmark}a–b). Among the uncalibrated reproductions of prior methods, Bajarūnas~\cite{ref4} had the lowest late-life MAE and RMSE on all three benchmarks. Relative to those forecasts, the pipeline reduced MAE from 3.072 to 1.612 cycles on FD002 (47.5\%), from 5.382 to 1.658 cycles on FD004 (69.2\%), and from 4.429 to 2.056 flights on N-CMAPSS (53.6\%). MAE decreased for 37 of 54 FD002 engines, 37 of 49 FD004 engines, and 30 of 34 N-CMAPSS paths. The paired 95\% intervals for the mean reduction excluded zero on all three benchmarks (Table~\ref{tab:gains}).

\begin{table}[!htb]
\caption{Late-life mean absolute error (MAE) and root mean squared error (RMSE) for matched test engines and observations. C-MAPSS benchmark tests score each eligible engine’s final observation. True RUL is uncapped and forecasts have no added common cap. Benchmark scores for DAST, CHARM-24, and the TAPER pipeline average three fits. Calibrated Bajarūnas forecasts are reduced near the end of life by a correction fitted to held-out training forecasts (Appendix~\ref{sec:C}). In panels (\textbf{a}) and (\textbf{b}), bold marks the lowest error.\label{tab:benchmark}}
\begin{wideblock}
\centering\fontsize{9.5}{11.5}\selectfont
\setlength{\tabcolsep}{0pt}\renewcommand{\arraystretch}{1.16}
\begin{minipage}[t]{0.61\linewidth}
\noindent\textbf{(a) C-MAPSS benchmark (cycles)}\par\smallskip
\begin{tabular}{J{0.357\linewidth}K{0.161\linewidth}K{0.161\linewidth}K{0.161\linewidth}K{0.160\linewidth}}
\toprule
 & \multicolumn{2}{c}{\textbf{FD002 (n = 54)}} & \multicolumn{2}{c}{\textbf{FD004 (n = 49)}} \\
\cmidrule(lr){2-3}\cmidrule(lr){4-5}
\textbf{Method} & \textbf{MAE} & \textbf{RMSE} & \textbf{MAE} & \textbf{RMSE} \\
\midrule
Wang et al.~\cite{ref3} & 5.193 & 6.752 & 6.251 & 7.790 \\
CiRNN~\cite{ref9} & 8.303 & 10.982 & 8.875 & 12.587 \\
DAST~\cite{ref5} & 4.083 & 5.291 & 6.459 & 8.036 \\
Bajarūnas~\cite{ref4} & 3.072 & 4.135 & 5.382 & 6.985 \\
\addlinespace[.34em]
Bajarūnas~\cite{ref4}, calibrated & 2.518 & 3.280 & 6.185 & 7.590 \\
\addlinespace[.34em]
\textbf{TAPER pipeline} & \textbf{1.612} & \textbf{2.102} & \textbf{1.658} & \textbf{2.207} \\
\bottomrule
\end{tabular}
\end{minipage}
\hfill
\begin{minipage}[t]{0.36\linewidth}
\noindent\textbf{(b) N-CMAPSS benchmark (flights)}\par\smallskip
\begin{tabular}{J{0.526\linewidth}K{0.237\linewidth}K{0.237\linewidth}}
\toprule
 & \multicolumn{2}{c}{\textbf{34 paths}} \\
\cmidrule(lr){2-3}
\textbf{Method} & \textbf{MAE} & \textbf{RMSE} \\
\midrule
Viale et al.~\cite{ref8} & 5.753 & 8.006 \\
CHARM-24~\cite{ref50} & 7.021 & 12.261 \\
Bajarūnas~\cite{ref4} & 4.429 & 6.707 \\
\addlinespace[.34em]
Bajarūnas~\cite{ref4}, calibrated & 3.842 & 6.125 \\
\addlinespace[.34em]
\textbf{TAPER pipeline} & \textbf{2.056} & \textbf{3.521} \\
\bottomrule
\end{tabular}
\end{minipage}
\par\medskip
\begin{minipage}[t]{1.00\linewidth}
\noindent\textbf{(c) C-MAPSS within-dataset auxiliary evaluation (cycles)}\par\smallskip
\begin{tabular}{J{0.193\linewidth}J{0.362\linewidth}K{0.111\linewidth}K{0.111\linewidth}K{0.111\linewidth}K{0.112\linewidth}}
\toprule
 &  & \multicolumn{2}{c}{\textbf{Prior method}} & \multicolumn{2}{c}{\textbf{TAPER pipeline}} \\
\cmidrule(lr){3-4}\cmidrule(lr){5-6}
\textbf{Test cohort} & \textbf{Prior method} & \textbf{MAE} & \textbf{RMSE} & \textbf{MAE} & \textbf{RMSE} \\
\midrule
FD002 (n = 52) & Bajarūnas~\cite{ref4} & 3.087 & 3.858 & 1.829 & 2.614 \\
 & Bajarūnas~\cite{ref4}, calibrated & 4.929 & 6.150 & 1.829 & 2.614 \\
\addlinespace[.34em]
FD004 (n = 50) & Zhang et al., DAST adaptation~\cite{ref5} & 5.529 & 8.078 & 1.964 & 2.619 \\
\bottomrule
\end{tabular}
\end{minipage}
\end{wideblock}
\end{table}

The pipeline also had lower late-life errors on the auxiliary C-MAPSS evaluations, which score multiple observations per engine (Table~\ref{tab:benchmark}c). On FD002, its MAE was 1.829 cycles, compared with 3.087 for Bajarūnas. On FD004, it was 1.964 cycles, compared with 5.529 for the DAST adaptation~\cite{ref5} trained with uncapped targets and Smooth L1 loss. These results cover more points within the late-life interval than the C-MAPSS benchmark tests, which score only the final observation of each eligible engine.

To test whether a forecast-level correction of overprediction closes this gap, we calibrated the Bajarūnas forecasts with a reduction fitted only to held-out training forecasts (Table~\ref{tab:benchmark} and Appendix~\ref{sec:C}). The calibration lowered late-life MAE from 3.072 to 2.518 cycles on FD002 and from 4.429 to 3.842 flights on N-CMAPSS. It raised MAE from 5.382 to 6.185 cycles on FD004 and from 3.087 to 4.929 cycles in the FD002 auxiliary evaluation. In all four cohorts, the correction reduced mean overprediction and increased mean underprediction. Relative to the calibrated forecasts, the paired 95\% intervals for the pipeline's MAE reduction were 0.417–1.420 cycles on FD002, 3.369–5.729 cycles on FD004, 0.858–2.878 flights on N-CMAPSS, and 2.558–3.637 cycles in the FD002 auxiliary evaluation.

To identify which errors account for the lower MAE, we measure underprediction and overprediction separately. Compared with the uncalibrated Bajarūnas forecasts, the mean positive error fell from 2.423 to 0.679 cycles on FD002, from 3.970 to 1.081 cycles on FD004, and from 4.051 to 1.661 flights on N-CMAPSS. This term counts a forecast at or below actual RUL as zero. Its reduction accounts for most of the MAE gain, while the mean underprediction term increased slightly on FD002 and N-CMAPSS (Appendix~\ref{sec:B.3}).

\begin{figure}[!t]
\begin{wideblock}
\centering
\includegraphics[width=\linewidth]{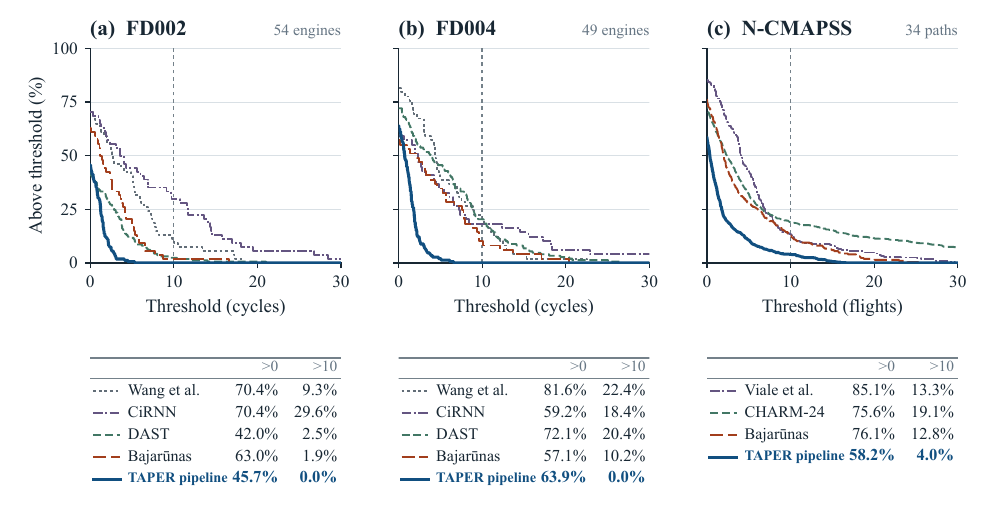}
\end{wideblock}
\caption{Overprediction in the last 10\% of life on the benchmarks. For the uncalibrated comparisons and the TAPER pipeline in Table~\ref{tab:benchmark}a–b, the curves show the fraction of forecasts that exceed actual RUL by more than the threshold, with equal weight per engine or path. Panels (\textbf{a}) and (\textbf{b}) use the final observation of 54 FD002 and 49 FD004 engines, respectively. Panel (\textbf{c}) uses 276 flight endpoints from 34 N-CMAPSS paths. The summaries give strict exceedance rates at 0 and 10 cycles or flights. Scoring retains each method's forecast rule.\label{fig:exceedance}}
\end{figure}

To examine the size of overpredictions, we compare their frequency across thresholds (Figure~\ref{fig:exceedance}). No late-life forecast from the TAPER pipeline exceeded actual RUL by more than 10 cycles on either C-MAPSS benchmark, compared with 1.9–29.6\% for the uncalibrated reproductions on FD002 and 10.2–22.4\% on FD004. On N-CMAPSS the corresponding rate above 10 flights was 4.0\%, compared with 12.8–19.1\%. Small overpredictions remained common. On FD002, the pipeline overpredicted at 45.7\% of observations and DAST at 42.0\%. On FD004, these rates were 63.9\% for the pipeline and 57.1\% for Bajarūnas.

\subsection{Sensor representation}\label{sec:5.2}

The benchmark comparison tests the full pipeline. To isolate the contribution of the multisensor representation given the same degradation history, we replace the 20 TAPER coordinates with 20 whole-life PCA coordinates and refit under the matched settings in Section~\ref{sec:4.2}. The clearest late-life benefit is on the N-CMAPSS benchmark (Table~\ref{tab:representations}). MAE falls from 3.247 to 2.056 flights, with a paired 95\% interval of 0.281 to 2.209 flights for the reduction. The intervals include zero in both C-MAPSS benchmark tests and all three auxiliary evaluations. In particular, FD004 changes from 1.855 to 1.658 cycles in the benchmark test and from 1.959 to 1.964 in the auxiliary test.

\begin{table}[!htb]
\caption{Late-life MAE when the final prediction procedure uses 20 whole-life principal component analysis (PCA) or TAPER coordinates. Both models share load preprocessing, degradation score history, predictor architecture, and test observations. The common scoring protocol applies no upper cap. Positive paired gains favor TAPER. C-MAPSS errors are in cycles and N-CMAPSS errors are in flights.\label{tab:representations}}
\begin{wideblock}
\centering\fontsize{9.5}{11.5}\selectfont
\setlength{\tabcolsep}{0pt}\renewcommand{\arraystretch}{1.20}
\begin{tabular}{J{0.272\linewidth}K{0.078\linewidth}K{0.193\linewidth}K{0.137\linewidth}K{0.320\linewidth}}
\toprule
 &  & \multicolumn{2}{c}{\textbf{Sensor representation}} &  \\
\cmidrule(lr){3-4}
\textbf{Test cohort} & \textbf{n} & \textbf{Whole-life PCA} & \textbf{TAPER} & \textbf{Paired gain [95\% interval]} \\
\midrule
FD002 benchmark & 54 & 1.641 & 1.612 & 0.029 [\ensuremath{-}0.115, 0.170] \\
FD002 auxiliary & 52 & 1.868 & 1.829 & 0.039 [\ensuremath{-}0.047, 0.127] \\
\addlinespace[.34em]
FD004 benchmark & 49 & 1.855 & 1.658 & 0.197 [\ensuremath{-}0.043, 0.480] \\
FD004 auxiliary & 50 & 1.959 & 1.964 & \ensuremath{-}0.006 [\ensuremath{-}0.124, 0.113] \\
\addlinespace[.34em]
N-CMAPSS benchmark & 34 & 3.247 & 2.056 & 1.192 [0.281, 2.209] \\
N-CMAPSS auxiliary & 14 & 2.896 & 2.566 & 0.330 [\ensuremath{-}0.710, 1.441] \\
\bottomrule
\end{tabular}
\end{wideblock}
\end{table}

To see whether the representation helps at other stages, we score the same FD004 benchmark forecasts over all 248 engines. The TAPER coordinates reduce midlife MAE from 7.899 to 7.020 cycles and overall MAE from 12.125 to 11.315 cycles, with paired 95\% intervals for the reductions of 0.374–1.406 and 0.327–1.298 cycles, respectively. The intervals include zero in early life and in the auxiliary evaluations. Appendix~\ref{sec:D} examines the role of terminal training windows and the ability to distinguish engines with similar current scores.

\subsection{Component removal on FD004}\label{sec:5.3}

To identify what contributes to the FD004 forecasts, we remove individual components of the full procedure (Table~\ref{tab:ablation}). After refitting, removing the TAPER coordinates increases benchmark late-life MAE from 1.658 to 2.376 cycles even with the degradation history retained. The paired increase has a 95\% interval of 0.150 to 1.585 cycles. The auxiliary increase is 0.181 cycles, with a 95\% interval of \ensuremath{-}0.030 to 0.376 cycles.

Removing cross-load alignment while retaining load-specific normalization increases late-life MAE by 0.580 cycles in the benchmark test and 0.373 cycles in the auxiliary test after refitting. Disabling end-time correction at inference, with the model weights fixed, increases MAE by 0.119 and 0.024 cycles, respectively. The comparison supports retaining aligned sensor information in this FD004 procedure. The correction has a smaller effect under the same evaluation.

\begin{table}[!htb]
\caption{Late-life MAE after removing one component from the full FD004 model. Error increases are relative to the full model on the same split, in cycles. Paired MAE differences are reported as mean ± standard deviation across engines.\label{tab:ablation}}
\begin{wideblock}
\centering\fontsize{9.5}{11.5}\selectfont
\setlength{\tabcolsep}{0pt}\renewcommand{\arraystretch}{1.20}
\begin{tabular}{J{.243\linewidth}@{\hspace{.012\linewidth}}J{.190\linewidth}K{.074\linewidth}K{.192\linewidth}K{.098\linewidth}K{.191\linewidth}}
\toprule
 &  & \multicolumn{2}{c}{\textbf{Benchmark (n = 49)}} & \multicolumn{2}{c}{\textbf{Auxiliary (n = 50)}} \\
\cmidrule(lr){3-4}\cmidrule(lr){5-6}
\textbf{Removed component} & \textbf{Refitting} & \textbf{MAE} & \textbf{Increase} & \textbf{MAE} & \textbf{Increase} \\
\midrule
\textbf{Full model} & Reference fit & \textbf{1.658} & Reference & \textbf{1.964} & Reference \\
\addlinespace[.34em]
TAPER sensor representation & Regressor and correction & 2.376 & 0.717 ± 2.654 & 2.145 & 0.181 ± 0.731 \\
Cross-load alignment & Score, axes, predictor, and correction & 2.238 & 0.580 ± 1.721 & 2.338 & 0.373 ± 0.850 \\
End-time correction & Disabled at inference & 1.777 & 0.119 ± 0.344 & 1.988 & 0.024 ± 0.247 \\
\bottomrule
\end{tabular}
\end{wideblock}
\end{table}

\subsection{Accuracy by life stage and cutoff}\label{sec:5.4}

The benchmark advantages vary across life stages (Table~\ref{tab:stages}). The TAPER pipeline has lower early-life and midlife MAE than the evaluated prior methods on C-MAPSS. It also has lower midlife MAE on N-CMAPSS, where all three prior methods do better in early life. The lowest early-life MAE on N-CMAPSS is 7.566 flights for Viale et al.~\cite{ref8}, compared with 10.061 for the TAPER pipeline.

\begin{table}[!htb]
\caption{Forecast accuracy by life stage. Panel (\textbf{a}) shows the percentage change in MAE from each uncalibrated reproduction in Table~\ref{tab:benchmark}a–b to the TAPER pipeline at matched observations within each life stage. Negative values favor the TAPER pipeline. Panel (\textbf{b}) summarizes its errors. C-MAPSS errors are in cycles and N-CMAPSS errors are in flights. Weighted absolute percentage error (WAPE) is defined in Appendix~\ref{sec:B.3}.\label{tab:stages}}
\begin{wideblock}
\centering\fontsize{9.5}{11.5}\selectfont
\setlength{\tabcolsep}{0pt}\renewcommand{\arraystretch}{1.16}
\begin{minipage}[t]{1.00\linewidth}
\noindent\textbf{(a) Relative MAE change on the benchmarks (\%)}\par\smallskip
\begin{tabular}{J{0.176\linewidth}J{0.251\linewidth}K{0.145\linewidth}K{0.145\linewidth}K{0.145\linewidth}K{0.138\linewidth}}
\toprule
\textbf{Benchmark} & \textbf{Prior method} & \textbf{Early life} & \textbf{Midlife} & \textbf{Last 10\%} & \textbf{Overall} \\
\midrule
FD002 & Wang et al.~\cite{ref3} & \ensuremath{-}9.8 & \ensuremath{-}46.0 & \ensuremath{-}69.0 & \ensuremath{-}26.5 \\
 & CiRNN~\cite{ref9} & \ensuremath{-}32.8 & \ensuremath{-}69.1 & \ensuremath{-}80.6 & \ensuremath{-}51.1 \\
 & DAST~\cite{ref5} & \ensuremath{-}35.5 & \ensuremath{-}51.7 & \ensuremath{-}60.5 & \ensuremath{-}41.6 \\
 & Bajarūnas~\cite{ref4} & \ensuremath{-}18.7 & \ensuremath{-}51.5 & \ensuremath{-}47.5 & \ensuremath{-}31.7 \\
\addlinespace[.34em]
FD004 & Wang et al.~\cite{ref3} & \ensuremath{-}23.5 & \ensuremath{-}68.3 & \ensuremath{-}73.5 & \ensuremath{-}48.8 \\
 & CiRNN~\cite{ref9} & \ensuremath{-}44.1 & \ensuremath{-}72.3 & \ensuremath{-}81.3 & \ensuremath{-}59.3 \\
 & DAST~\cite{ref5} & \ensuremath{-}31.5 & \ensuremath{-}63.3 & \ensuremath{-}74.3 & \ensuremath{-}48.0 \\
 & Bajarūnas~\cite{ref4} & \ensuremath{-}39.0 & \ensuremath{-}66.8 & \ensuremath{-}69.2 & \ensuremath{-}52.7 \\
\addlinespace[.34em]
N-CMAPSS & Viale et al.~\cite{ref8} & +33.0 & \ensuremath{-}23.0 & \ensuremath{-}64.3 & \ensuremath{-}0.4 \\
 & CHARM-24~\cite{ref50} & +16.8 & \ensuremath{-}30.6 & \ensuremath{-}70.7 & \ensuremath{-}11.7 \\
 & Bajarūnas~\cite{ref4} & +21.8 & \ensuremath{-}5.6 & \ensuremath{-}53.6 & +5.7 \\
\bottomrule
\end{tabular}
\end{minipage}
\par\medskip
\begin{minipage}[t]{1.00\linewidth}
\noindent\textbf{(b) TAPER pipeline error}\par\smallskip
\begin{tabular}{J{0.256\linewidth}K{0.138\linewidth}K{0.138\linewidth}K{0.159\linewidth}K{0.141\linewidth}K{0.168\linewidth}}
\toprule
 & \multicolumn{4}{c}{\textbf{MAE by life stage}} &  \\
\cmidrule(lr){2-5}
\textbf{Test cohort} & \textbf{Early life} & \textbf{Midlife} & \textbf{Last 10\%} & \textbf{Overall} & \textbf{Overall WAPE} \\
\midrule
FD002 benchmark & 25.202 & 6.871 & 1.612 & 12.003 & 13.73\% \\
FD002 auxiliary & 28.567 & 6.768 & 1.829 & 16.842 & 15.34\% \\
\addlinespace[.34em]
FD004 benchmark & 24.726 & 7.020 & 1.658 & 11.315 & 12.42\% \\
FD004 auxiliary & 45.408 & 10.104 & 1.964 & 26.476 & 20.38\% \\
\addlinespace[.34em]
N-CMAPSS benchmark & 10.061 & 5.510 & 2.056 & 7.173 & 21.05\% \\
N-CMAPSS auxiliary & 9.933 & 5.091 & 2.566 & 7.010 & 18.80\% \\
\bottomrule
\end{tabular}
\end{minipage}
\end{wideblock}
\end{table}

The earlier-life results affect overall rankings. On N-CMAPSS, overall MAE is 7.173 flights for the TAPER pipeline and 6.785 for Bajarūnas. The early-life increase outweighs the combined midlife and late-life reductions (Appendix~\ref{sec:B.3}). Bajarūnas and Viale et al. also have lower overall RMSE (Table~\ref{tab:detailed-stages}). On C-MAPSS, the pipeline has lower overall MAE than the evaluated prior methods, at 12.003 cycles on FD002 and 11.315 on FD004 (Tables~\ref{tab:stages}b and \ref{tab:phm08}). The full-test PHM08 penalty is lower for Wang et al. on FD002 and DAST on FD004, showing that the ranking also depends on the cost assigned to errors across the entire test.

To test sensitivity to the late-life cutoff, we score the same forecasts in the final 5\%, 10\%, 15\%, and 20\% of life. MAE favors the TAPER pipeline over Bajarūnas at all four cutoffs on the three benchmarks, and over the corresponding comparisons on both auxiliary C-MAPSS tests (Tables~\ref{tab:benchmark-cutoffs}–\ref{tab:auxiliary-cutoffs}). From the 5\% to 20\% cutoff, the reduction rises from 53.6\% to 72.1\% on FD004 and falls from 60.4\% to 42.1\% on N-CMAPSS. The 5\% C-MAPSS benchmark groups contain 19 FD002 engines and 14 FD004 engines. The windows overlap, so the comparisons show sensitivity to the scoring window on the same forecasts.

\FloatBarrier

\section{Discussion}\label{sec:6}

\subsection{Late-life benchmark gains}\label{sec:6.1}

The full pipeline's principal benefit is lower error near the end of life. Much of the MAE reduction comes from lower mean overprediction, and large overpredictions become less frequent on all three benchmarks (Table~\ref{tab:benchmark} and Figure~\ref{fig:exceedance}). Some comparisons on C-MAPSS still show more frequent small overpredictions. This distinction matters when little operating time remains, because measuring how often the error is positive misses changes in its size.

The benchmark comparison measures the combined effect of each prediction procedure. We match the test engines, observations, and targets, and each method retains its own observation window and training choices. For example, the fixed CHARM-24 comparator uses 1 Hz measurements from selected flight segments~\cite{ref50}, and the TAPER pipeline uses 96 samples per flight (Appendix~\ref{sec:C}). For N-CMAPSS, scoring uses matched flight endpoints. The controlled tests measure individual choices within the pipeline.

\subsection{Roles of pipeline components}\label{sec:6.2}

Similar degradation scores can accompany different sensor changes (Figure~\ref{fig:observations}). In a matched comparison of N-CMAPSS paths, an MLP estimated gaps in RUL more accurately with TAPER coordinates than with whole-life PCA (Appendix~\ref{sec:D.2}). In the full pipeline, the clearest late-life gain from replacing whole-life PCA with TAPER also occurred on N-CMAPSS under matched load preprocessing, degradation history, and predictor architecture (Table~\ref{tab:representations}). The matched-MLP comparison of fitting windows also shows a clearer benefit from terminal windows on N-CMAPSS than on FD004 (Appendix~\ref{sec:D.1}). Within the complete FD004 pipeline, replacing the representation shows a clearer gain at midlife (Section~\ref{sec:5.2}).

Alignment and sensor coordinates contribute to the FD004 forecasts under the removal conditions in Table~\ref{tab:ablation}. Alignment has a different effect in the separate N-CMAPSS MLP comparison, where it increases late-life MAE despite reducing differences between nearby sensor observations at different loads (Appendix~\ref{sec:D.3}). The change in MAE from using score rates in place of past scores varied across the tested configurations (Appendix~\ref{sec:E}). On FD004, the comparison with the reference trajectory MLP meets the 5\% accuracy-retention margin at midlife. The late-life upper bounds exceed the margin (Appendix~\ref{sec:F.2}).

\subsection{Limitations}\label{sec:6.3}

The results apply to the simulated operating conditions and degradation modes evaluated here. The paired intervals quantify variation across evaluation engines conditional on the fitted models.

We use each engine's reference endpoint to identify the last 10\% of life for scoring. In N-CMAPSS, the reference endpoint is the end of the recorded trajectory. Two auxiliary records end at flight 100, and Appendix~\ref{sec:G.3} reports the effect of applying a 100-flight prediction cap. Evaluating maintenance decisions would require operational records with known endpoints and an explicit decision rule.

\section{Conclusions}\label{sec:7}

The TAPER pipeline combines load-aligned sensor patterns with degradation history in a single predictor of turbofan RUL under varying operating conditions. At matched benchmark observations in the last 10\% of life, the pipeline reduced MAE by 47.5\% on C-MAPSS FD002, 69.2\% on C-MAPSS FD004, and 53.6\% on N-CMAPSS relative to the uncalibrated forecasts reproduced using the method of Bajarūnas et al. (Table~\ref{tab:benchmark}). Lower mean overprediction accounted for most of these reductions.

In the matched representation comparison, TAPER coordinates yielded their clearest late-life benefit on the N-CMAPSS benchmark (Table~\ref{tab:representations}). On the same benchmark, the full pipeline's late-life gain accompanied a 5.7\% increase in overall MAE relative to Bajarūnas (Table~\ref{tab:stages}). Some C-MAPSS comparisons also showed more frequent overprediction alongside fewer large overestimates (Figure~\ref{fig:exceedance}). These results show why evaluating forecasts for maintenance planning requires examining how error size and direction vary over an engine's life.

\FloatBarrier

\section*{Declarations}
\begingroup
\small
\setlength{\parindent}{0pt}
\setlength{\parskip}{5pt}

\textbf{Author Contributions.} Conceptualization, S.K. and S.P.; methodology, S.K. and S.P.; software, S.P.; validation, J.P.; formal analysis, S.P.; investigation, Y.L.; data curation, Y.L.; writing---original draft preparation, S.K. and S.P.; writing---review and editing, J.P. and H.L.; visualization, S.P.; supervision, H.L.; funding acquisition, H.L. S.K. and S.P. contributed equally to this work.

\textbf{Funding.} This work was supported by the Ministry of SMEs and Startups (MSS), Republic of Korea, under Grant No.~\mbox{RS-2024-00444819}.

\textbf{Institutional Review Board Statement.} Not applicable.

\textbf{Informed Consent Statement.} Not applicable.

\textbf{Data Availability Statement.} For the C-MAPSS benchmarks, raw engine records are available from the \href{https://data.nasa.gov/dataset/cmapss-jet-engine-simulated-data}{NASA open data repository}. The dataset paper~\cite{ref2} describes the N-CMAPSS data, which NASA lists in its \href{https://www.nasa.gov/ames/intelligent-systems/pcoe/datasets/}{Prognostics Center of Excellence data repository}.

\textbf{Acknowledgments.} The authors used OpenAI Codex (GPT-6 family) in 2026 to assist with drafting, translation, editing, conceptual figures, data visualization code, and the aggregation and interpretation of saved predictions. The authors reviewed and edited the output and take full responsibility for the content of this publication.

\textbf{Conflicts of Interest.} Howoong Lee reports financial support from the Ministry of SMEs and Startups, Republic of Korea. The other authors declare no conflicts of interest. The funder had no role in selecting the research topic, designing or conducting the study, collecting, analyzing, or interpreting the data, writing the manuscript, or deciding to publish the results.

\endgroup

\clearpage
\bibliographystyle{unsrtnat}
\bibliography{TAPER_references}

\clearpage
\appendix
\titleformat{\section}{\large\bfseries\raggedright}{Appendix~\thesection.}{.5em}{}
\setcounter{figure}{0}
\setcounter{table}{0}
\setcounter{equation}{0}
\renewcommand{\thefigure}{A\arabic{figure}}
\renewcommand{\thetable}{A\arabic{table}}
\renewcommand{\theequation}{A\arabic{equation}}
\renewcommand{\theHfigure}{app.\arabic{figure}}
\renewcommand{\theHtable}{app.\arabic{table}}
\renewcommand{\theHequation}{app.\arabic{equation}}

\section{Implementation Settings}\label{sec:A}

\subsection{Load preprocessing}\label{sec:A.1}

To identify operating regimes for load-specific normalization, we clustered up to 6,000 observations of standardized operating conditions. We considered at most 10 cluster centers, with the number of unique operating-condition vectors in the sample as a further upper bound. Among candidates for which adding one center reduced the within-cluster sum of squared distances to less than one eighth of its previous value, we selected the candidate with the largest proportional reduction. If no candidate met this criterion, we rounded the cube root of the number of training engines to the nearest integer and constrained it to the range from 2 to the upper bound on the number of centers. We used one center if the sample contained only one unique operating condition.

To fit each sensor regression, we subtract the cluster center from the globally standardized operating variables, divide by their within-cluster standard deviations floored at 0.025, and clip the resulting inputs to \([-5,5]\) before forming linear and quadratic terms. The squared-error objective uses a regularization coefficient of \(0.005n_k\) for a cluster with \(n_k\) training observations and an intercept penalty of \(10^{-7}\). Let \(\bar s_{kj}\) be the training mean of sensor \(j\) in cluster \(k\). We set the normalized value to zero when the residual standard deviation is at most \(\max(10^{-6},10^{-7}|\bar s_{kj}|)\) and clip all other normalized values to \([-12,12]\).

For cross-load fitting, let \(D\) be the median training run endpoint. A source-cluster observation at \(t\) was paired with the linear interpolation between the nearest reference-cluster observations at \(t_-\) and \(t_+\) when \(t_+-t_-\leq\max(3,0.10D)\). When both clusters were present in the same flight, we paired their flight means. We used the identity map for identical clusters or when there were no valid pairs. At inference, we applied the fitted maps to the observed record only.

To bring normalized readings from different loads into common coordinates, we fitted cross-load transformations with pair weights \([1+(t-t_-)(t_+-t)/\max(1,0.10D)]^{-1}\), normalized to sum to one for each pair of clusters. Ridge regression used a regularization coefficient of 0.01 for the transformation matrix and \(10^{-7}\) for the intercept. Local linear smoothing used a time scale of \(\max(1.5,0.045D)\). In the endpoint-based approach, we estimated the standardization parameters for the smoothed states at 20 evenly spaced observations from the fifth observation to the end of each training engine's record. We used a standard deviation floor of 0.08 and clipped the standardized states to \([-10,10]\). In the trajectory-based approach, we estimated the standardization parameters from all training time points. Coordinates with a standard deviation below \(10^{-5}\) were assigned a scale of 1, and smoothed standardized states were clipped to \([-8,8]\).

\subsection{Projections and degradation history}\label{sec:A.2}

To compute a projection coordinate, let \(\mathbf z\) be the input standardized using the corresponding training sample set, \(\mathbf v_j\) a principal direction, and \(\mathbf c\) the projection center. The coordinate is \(\mathbf v_j^{\mathsf T}(\mathbf z-\mathbf c)/a_j\), where \(a_j\) is the scale for direction \(j\). We fill any unused coordinates with zeros.

For the whole-life axes, we sampled \(\mathbf p_t\) at 16 evenly spaced times from the sixth observation to the end of each training record. The state and change projections each use one sample per training engine. If \(\mathcal E_i\) is the set of its final \(m\) observation indices, the state sample is \(|\mathcal E_i|^{-1}\sum_{\ell\in\mathcal E_i}\mathbf x_{i,\ell}\) and the change sample is \(|\mathcal E_i|^{-1}\sum_{\ell\in\mathcal E_i}(\mathbf x_{i,\ell}-\mathbf x_{i,\max(1,\ell-h_m)})\).

To set the profile and near-end windows, the endpoint-based approach rounds \((0.06D,\allowbreak 0.08D,\allowbreak 0.025D)\) to obtain \((h_s,h_m,m)\), with minimum lags of one observation and a minimum window of two. The trajectory-based approach uses 12, 16, and 5 observations, respectively. The initial averaging window contains the larger of three observations and \(0.075D\) rounded to the nearest integer in the endpoint-based approach, and 15 observations in the trajectory-based approach.

Projection scaling starts with standard deviation floors of 0.08, 0.10, and 0.06 for the whole-life, terminal-state, and terminal-change samples, respectively. We clipped the whole-life training samples and the corresponding new inputs to \([-6,6]\) after standardization. In the endpoint-based approach, we used the mean of the standardized vectors in each sample set as the projection center. We set \(a_j\) to the square root of the corresponding principal-component eigenvalue after applying a floor of 0.04. The trajectory-based approach applied no additional centering after standardization. It used an eigenvalue floor of 0.01 for the whole-life principal components. For the terminal-state and terminal-change axes, we computed \(a_j\) by applying a floor of \(10^{-6}\) to the singular value and dividing by the square root of the training sample size.

To fit the endpoint-based score, let \(L_i\) be the training observations from the sixth cycle or flight onward for which \(r_{it}\leq 1.4\max(3,\operatorname{round}(0.11D))\). For \(n\) training engines, define \(\mathbf d_{it}=\boldsymbol\phi_{it}-\boldsymbol\phi_{iT_i}\) and \(\mathbf e_i=\boldsymbol\phi_{iT_i}-\bar{\boldsymbol\phi}_{\mathrm{end}}\), where the bar denotes the mean over training endpoints. We fit the axis by minimizing
\begin{equation}\label{eq:A1}
\frac1n\sum_{i=1}^n\left[
\frac{1}{|L_i|}\sum_{t\in L_i}
(\boldsymbol\beta^\mathsf T\mathbf d_{it}-r_{it})^2
+(\boldsymbol\beta^\mathsf T\mathbf e_i)^2
\right]+0.012\|\boldsymbol\beta\|^2 .
\end{equation}

The first term fits remaining counts using differences from each engine's own endpoint. The second penalizes variation across the training endpoints. For prediction, we project \(\boldsymbol\phi_t-\bar{\boldsymbol\phi}_{\mathrm{end}}\) onto the fitted axis and divide by the mean decrease per observation measured over a lag of \(\operatorname{round}(0.05D)\) observations ending at each training endpoint, with a floor of 0.05 on the divisor.

To fit the trajectory-based score, we alternate an engine-specific curve fit with a shared axis fit. Starting from the sixth observation, we fit \(1-\exp(-r_{it}/\kappa_i)\) to the current scores by least squares with a free intercept and amplitude and with \(\kappa_i\) bounded between 8 and 220 cycles or flights. With \(\kappa_i\) fixed, write \(s_{it}=1-\exp(-r_{it}/\kappa_i)\). The weights \(w_{it}\) divide each engine's weight equally between its full eligible record and its last 10\%, uniformly within each set. Using the feature differences \(\mathbf d_{it}\) and \(\mathbf e_i\) defined above, the axis \(\boldsymbol\beta\) and engine amplitudes \(\alpha_i\) minimize
\begin{equation}\label{eq:A2}
\begin{aligned}
&\frac1n\sum_{i=1}^{n}\left[\sum_t w_{it}(\boldsymbol\beta^{\mathsf T}\mathbf d_{it}-\alpha_i s_{it})^2
 +(\boldsymbol\beta^{\mathsf T}\mathbf e_i)^2\right] + 0.01\|\boldsymbol\beta\|^2,\\
&\text{subject to }\boldsymbol\beta^{\mathsf T}\mathbf v=12.
\end{aligned}
\end{equation}

Here \(\mathbf v\) averages each engine's feature vector 12 observations before its endpoint minus its endpoint feature vector. For shorter records, we use the first observation and multiply its difference by 12 divided by the available lag. The constraint sets the mean signed score decrease over this lag to 12 points. We initialize the axis with an endpoint regression on the standardized aligned states and apply three updates at each feature stage, first using those states, then adding change-direction interactions, and finally adding local basis features. At each update, we center the score on the training endpoints.

To encode score history, the trajectory-based score uses lags of 6, 16, 40, and 80 observations. The endpoint-based score uses lags of 3\%, 8\%, 20\%, and 40\% of \(D\), rounded to the nearest integer. Each lag is at least one observation.

\subsection{Predictors and training}\label{sec:A.3}

The endpoint-based MLP uses hidden layers of widths 80, 48, and 24 with SiLU activations. Its output \(g_t\) gives the initial forecast \(u_t=\max(0,q_t+0.115Dg_t)\) in cycles or flights.

To estimate traversal times, the trajectory-based predictor works in units of \(U=D/200\) cycles or flights. A 48- and 32-unit encoder supplies outputs \(\xi_t\) and \(\zeta_{tj}\) through linear heads. The endpoint score is \(\hat e_t=e_0+12\tanh(\xi_t/12)\), where \(e_0\) is the median rescaled training endpoint score. The ten positive traversal coefficients are \(a_{tj}=a_j^0\exp[3\tanh(\zeta_{tj}/3)]\). We obtain \(a_j^0\) by stage-balanced nonnegative least squares on the rescaled training remaining times, using the observed training endpoint scores in the calculation below and clipping the resulting coefficients to \([5,2000]\).

Given the endpoint score, let \(Q_0=q_t/U\), and let \(Q_1,\ldots,Q_4\) be the scores at the four lags reconstructed from their rates and elapsed times, also divided by \(U\). The last score \(Q_5=q_{\mathrm{init}}/U\) is the mean initial score. For each score \(Q_\ell\), we compute its position \(p_\ell\) and the estimated remaining traversal time \(G_t(p_\ell)\) using
\begin{equation}\label{eq:A3}
\begin{aligned}
p_\ell &= \frac{Q_\ell-\hat e_t}{\max(d_{\min},Q_5-\hat e_t)},\\
G_t(p) &= \sum_{j=0}^{9} a_{tj}
  \min\{k_{j+1}-k_j,\max(0,p-k_j)\}.
\end{aligned}
\end{equation}

The span floor \(d_{\min}\) is the larger of 2 and half the first percentile of training initial-to-endpoint score differences in rescaled units. The interval boundaries \((k_j)_{j=0}^{10}\) are \(0,.06,.13,.23,\allowbreak .36,.50,.65,\allowbreak .79,.90,.98,100\).

To compare estimated traversal times with observed elapsed times, let \(\ell_0=0\) and let \(\ell_1,\ldots,\ell_4\) be the four lags in units of \(U\), bounded by the time since the first observation. For the initial score, \(\ell_5\) is the lag from the current observation to the mean time of the available initial window, with a minimum of \(\ell_4\). The observed interval is \(\delta_j=\ell_j-\ell_{j-1}\), and its estimated traversal time is \(b_j=\max(0,G_t(p_j)-G_t(p_{j-1}))\) for \(j=1,\ldots,5\). We estimate a pace multiplier by weighted least squares with a penalty toward one and compute the pace feature as
\begin{equation}\label{eq:A4}
\operatorname{clip}\!\left(\frac{4+\sum_{j=1}^{5}w_j b_j\delta_j}{4+\sum_{j=1}^{5}w_j b_j^2},\,0.2,\,5\right)^{\eta},
\qquad w_j=\frac{\mathbf 1\{\delta_j>0\}}{4+(0.35\delta_j)^2}.
\end{equation}

The exponent \(\eta\) is estimated from training trajectories as the median regularized slope relating logarithms of successive passage times across score bands, clipped to \([0,1]\). The final regressor combines the encoder activations with \(p_0\), \(G_t(p_0)/100\), the five \(b_j/40\), and pace. We clip these eight features to \([-6,6]\). A 16-unit hidden layer produces the adjustment \(\rho_t\), giving \(u_t=U\max(0,Q_0+20\rho_t)\). The end-time correction in Appendix~\ref{sec:A.4} is then applied where appropriate.

To give greater weight to shorter remaining lives, the endpoint-based MLP weights the Smooth L1 loss for the true remaining count \(r\) by \(1/(1+r/(0.30D))\), with a transition width of \(\max(0.5,0.007D)\). The trajectory-based predictor trains on the rescaled target \(r^\ast=r_{it}/U\). With \(S_\delta\) denoting the Smooth L1 loss with transition width \(\delta\), its loss for observation \(t\) is
\begin{equation}\label{eq:A5}
\frac{S_{1.5}(Q_0+20\rho_t-r^\ast)}{1+r^\ast/65}
+0.25\,S_{1.5}(\hat e_t-q_{iT_i}/U).
\end{equation}

Both predictors compute the RUL loss before nonnegative clipping. The auxiliary term uses the observed terminal score \(q_{iT_i}\) of the same training engine. Both predictors use AdamW with an initial learning rate of 0.0016 and weight decay of 0.003. The minimum learning rates in the cosine schedules are 0.00010 for the MLP and 0.00012 for the trajectory-based predictor. The MLP uses a batch size of 288 for 2,400 updates, and the trajectory-based predictor uses a batch size of 320 for 2,200 updates.

The TAPER pipeline comparisons in Tables~\ref{tab:benchmark}–\ref{tab:ablation} use the endpoint-based MLP or the trajectory-based predictor under the conditions in Appendix~\ref{sec:B.2}. Table~\ref{tab:reference} tests accuracy retention against the reference trajectory MLP defined in Appendix~\ref{sec:F.2}.

For the sensor-representation comparison in Table~\ref{tab:matched-mlps}a, the MLP with past degradation scores adds its scaled output to the current score. On FD002 and N-CMAPSS, it uses the endpoint-based score, hidden layers of widths 80, 48, and 24, and 2,400 updates with a batch size of 288. On FD004, it uses the trajectory-based score, hidden layers of widths 48, 32, and 29, the auxiliary endpoint loss, and 2,200 updates with a batch size of 320. The training-window comparison in Figure~\ref{fig:windows} and Table~\ref{tab:fitting-windows} uses these same dataset-specific MLPs and past score inputs.

For the comparisons in Tables~\ref{tab:terminal-axes}, \ref{tab:matched-mlps}b, \ref{tab:load-preprocessing}, \ref{tab:late-scores}, and \ref{tab:midlife-scores}, the shared MLP adds its scaled output to the weighted mean training RUL. It uses hidden layers of widths 80, 48, and 24, SiLU activations, Smooth L1 loss, and AdamW. It runs for 2,400 updates with a batch size of 288. The MLP with sensor coordinates and elapsed counts in Tables~\ref{tab:matched-mlps}b and \ref{tab:load-preprocessing} has its degradation score inputs set to zero. Table~\ref{tab:terminal-axes} supplies the current and initial scores, their difference, and rates of change, and Tables~\ref{tab:late-scores} and \ref{tab:midlife-scores} vary the score inputs.

\subsection{End-time correction}\label{sec:A.4}

To put changes in predicted end time on a comparable scale, the end-time correction uses the local error scale \(a_t=2D/200+0.15u_t\). The time scales for exponential smoothing of prior predicted end times are \(0.012D,0.04D,0.12D\), each with a minimum of one cycle or flight. We divide the difference between the current predicted end time and each smoothed estimate by \(a_t\), clip it to \([-6,6]\), and form a vector that includes an intercept. We linearly interpolate weights between the knots \(0,0.05,0.10,0.25,0.50,0.80,1\) of the estimated remaining-life fraction \(\hat p_t\). We form the input \(\mathbf g_t\) by multiplying the weights by the vector of differences. Using out-of-fold forecasts for the training engines, we fit \(\boldsymbol\gamma\) by stage-balanced pseudo-Huber regression of \((u_t-r_{it})/a_t\) on \(\mathbf g_t\). The corrected prediction is \(c_t=\max\{0,u_t-a_t\operatorname{clip}(\mathbf g_t^{\mathsf T}\boldsymbol\gamma,-3,3)\}\).

\FloatBarrier

\section{Evaluation Details and Metric Definitions}\label{sec:B}

\subsection{Data and test splits}\label{sec:B.1}

FD002 and FD004 each cover six operating conditions. FD002 simulates high-pressure compressor degradation, and FD004 includes degradation involving the high-pressure compressor and fan.

The C-MAPSS evaluation uses cycle-level records, each with 21 sensor readings and three operating settings. We did not use the component fault labels of the test engines as prediction inputs. In the C-MAPSS benchmark, the end time \(T_i\) of engine \(i\) is the sum of its last observed cycle \(t_i^{\mathrm{obs}}\) and the true remaining count supplied for that observation. For the within-dataset auxiliary evaluation, we set aside the benchmark training engines whose identifiers had a remainder of 1 when divided by 5 and refitted the models on the remaining engines.

For the corresponding flight-level predictions in N-CMAPSS, we used 96 evenly spaced samples per flight of 14 sensor readings, altitude, Mach number, throttle angle, and fan inlet temperature. We used records from DS01–DS07, DS08a, and DS08c and identified different operating realizations of the same degradation path using the simulator's latent degradation history. The 60 benchmark training records represented 56 distinct paths. Among the 39 test records, we excluded two whose degradation paths overlapped those in the benchmark training data and three duplicates within the test data. For the within-dataset auxiliary evaluation, we set aside 14 of the 56 benchmark training paths for evaluation and trained on the remaining 42. Records for five of the 56 benchmark training paths ended at flight 100, and two of those paths were part of the auxiliary test set.

In both datasets, we built each forecast from the sensor readings, operating conditions, and elapsed counts available from the first observation through that forecast time. Evaluations with repeated predictions began at the sixth observation, after the first five observations were available. In the C-MAPSS benchmark, each engine contributed its last observation to a single life stage. In evaluations with repeated predictions, an engine could contribute to multiple stages. For N-CMAPSS analyses that applied the 100-flight prediction cap, predictions at elapsed flight count \(t\) were clipped to \([0,100-t]\). The end of the record determines the reference RUL regardless of whether the prediction cap is applied.

\subsection{Comparison conditions}\label{sec:B.2}

To assess the complete RUL pipeline (Table~\ref{tab:benchmark}), we compared it with Wang et al.~\cite{ref3}, CiRNN~\cite{ref9}, DAST~\cite{ref5}, and Bajarūnas et al.~\cite{ref4} on C-MAPSS and with Viale et al.~\cite{ref8}, CHARM-24~\cite{ref50}, and Bajarūnas et al.~\cite{ref4} on N-CMAPSS. We matched the training engines, test engines, and prediction times and scored all forecasts against the reference RUL defined in Appendix~\ref{sec:B.1}. Each prior method used its own inputs and training settings and retained any method-specific prediction bounds (Appendix~\ref{sec:C}). The common scoring protocol imposed no upper prediction bound.

To isolate the contribution of the sensor representation in the final pipeline (Table~\ref{tab:representations}), we held the training and test engines, prediction times, sensor and operating records, load preprocessing, elapsed counts, and degradation score inputs fixed within each cohort. Both conditions received the current and initial scores and the same four rates of change. The whole-life PCA model used 20 axes fitted jointly to \(\mathbf p_t\) and \(\Delta_{h_m}\mathbf x_t\) at 16 evenly spaced observations per training engine. TAPER used 12 whole-life axes, four terminal-state axes, and four terminal-change axes. We fitted each predictor separately with the same architecture and training settings. Both representations used the MLP with the endpoint-based degradation score in FD002 and N-CMAPSS and the trajectory-based predictor in FD004. For FD004, we also refitted the end-time correction separately for each representation, using out-of-fold predictions from the same internal training splits and the procedure in Appendix~\ref{sec:A.4}. Both conditions followed the common scoring protocol.

To assess individual operations in the FD004 pipeline (Table~\ref{tab:ablation}), we replaced the cross-load transformations with identity matrices and retained load-specific normalization and the trajectory-based predictor architecture. We refitted the degradation-score axes, sensor axes, predictor, and end-time correction. In the sensor-representation ablation, we retained alignment and the degradation-score axes, set the inputs corresponding to \(B_t\) to zero, and refitted the predictor and end-time correction. Both ablations fitted the correction coefficients to predictions from the same internal training splits. To isolate the effect of end-time correction itself, we used the same fitted weights and disabled only that correction at inference.

To compare whole-life PCA with TAPER in an MLP that uses past degradation scores, we supplied the same load-normalized and cross-load-aligned records, elapsed counts, and current, initial, and four past degradation scores in both conditions (Table~\ref{tab:matched-mlps}a). The whole-life PCA model used \(\mathbf p_t\) from Equation~\eqref{eq:2} together with \(\Delta_{h_m}\mathbf x_t\) to fit 20 axes across the training lifetimes. TAPER used 12 whole-life axes and eight terminal axes. Within each dataset, we refitted the same MLP for both representations and added its scaled output to the current degradation score. FD002 and N-CMAPSS used the endpoint-based score. FD004 used the trajectory-based score and the auxiliary endpoint loss. Appendix~\ref{sec:A.3} gives the training settings, and Appendix~\ref{sec:G.3} reports sensitivity to the N-CMAPSS prediction cap.

To compare whole-life PCA with TAPER using only sensor coordinates and elapsed counts (Table~\ref{tab:matched-mlps}b), we used load-specific normalization with cross-load alignment disabled and the same MLP architecture across datasets. The elapsed count entered the MLP on both linear and logarithmic scales. We obtained RUL by rescaling the regressor output around the weighted mean training RUL (Appendix~\ref{sec:A.3}). After computing \(\mathbf p_t\) from Equation~\eqref{eq:2} at 16 evenly spaced observations from the sixth observation to the end of each training record, we fitted 20 whole-life axes for PCA. TAPER fitted 12 axes to the same samples and used four terminal-state and four terminal-change axes. We fitted the predictor separately for each representation.

To examine whether the sensor representations distinguish RUL in engines of similar age and current degradation score (Appendix~\ref{sec:D.2}), we first identified the benchmark observations in the last 10\% of life. We then paired observations with the same elapsed count and a score difference of at most \(0.025D\), where \(D\) is the median life of the training engines for that evaluation. We selected eligible pairs in ascending order of score difference and used each engine at most once. For each regressor in Table~\ref{tab:matched-mlps}a, we calculated the absolute difference between the predicted and true RUL gaps for the paired engines and averaged across three training initializations and all pairs.

To separate the effects of load-specific normalization and cross-load alignment, Table~\ref{tab:load-preprocessing} compares three conditions using the MLP with sensor coordinates and elapsed counts from Table~\ref{tab:matched-mlps}b. The first standardized each sensor using the mean and standard deviation of all training observations. The second applied load-specific normalization, and the third added cross-load alignment. The intercluster transformations were identity matrices in the first two conditions. All three conditions used the same number of coordinates per reference cluster, aggregation, smoothing, and predictor architecture and training settings. We refitted the sensor projections and the predictor for each condition. Table~\ref{tab:load-preprocessing}a varies preprocessing with TAPER as the representation. Table~\ref{tab:load-preprocessing}b compares 20-dimensional whole-life PCA and TAPER under each preprocessing condition with the same raw records and elapsed-count inputs.

To measure what alignment changes before prediction, we tested whether it reduces differences between nearby sensor observations on the test engines. In C-MAPSS, we paired observations from one load with bracketing observations from a reference load on the same engine, using the time limit and interpolation rule in Appendix~\ref{sec:A.1}. In N-CMAPSS, we used flights in which both loads occurred. We included sensors whose global training standard deviation and within-regime residual standard deviations for both loads exceeded their respective floors. We expressed each difference in units of the corresponding sensor's global training standard deviation. We then took the root mean square across sensors for each pair, averaged across pairs within each engine, and weighted engines equally. This diagnostic uses sensor values before temporal smoothing.

To examine how the sensor representation and score history contribute jointly, we used the MLP architecture in Table~\ref{tab:matched-mlps}a and took whole-life PCA with past scores as the reference. Three comparisons replaced the PCA coordinates with TAPER coordinates, replaced past scores with rates of change, or made both substitutions. Rates were computed over the same intervals as the past scores. We held the training and test splits, load preprocessing, predictor architecture, and initializations fixed and fitted each predictor separately (Appendix~\ref{sec:E}).

To distinguish the contribution of supplying degradation scores from that of expressing their history as rates, we compared four conditions with load-specific normalization, cross-load alignment, and TAPER held fixed (Tables~\ref{tab:late-scores}–\ref{tab:midlife-scores}). The MLP received no scores, only the current score, or the current and initial scores together with either past scores or the corresponding rates of change. Its scaled output was added to the weighted mean training RUL in all four conditions. Every condition kept the elapsed count and its logarithm. In the condition without scores, we set the seven score-derived inputs to zero. We matched training and evaluation engines, observation times, training budgets, sample selection, and initializations, and fitted the predictor separately for each condition.

To assess whether the choice of score and predictor affected the results, we separately fitted the MLP with the endpoint-based degradation score and the trajectory-based predictor. The control that selected an approach by final RUL error in internal training validation used the same end-time correction rule as the TAPER pipeline. For the split sensitivity analysis, we used hashes of the sensor and operating-condition records from the first six observations of each training engine to create additional splits with approximately 20\% held out for evaluation (Appendix~\ref{sec:F.1}). The training and test sizes were 208/52 for FD002, 199/50 for FD004, and 45/11 for N-CMAPSS. We assessed FD004 accuracy retention against the reference trajectory MLP defined in Appendix~\ref{sec:F.2}.

\subsection{Metrics and resampling}\label{sec:B.3}

To give engines equal weight despite differing numbers of observations, let \(\mathcal I_S\) be the set of engines evaluated in life stage \(S\), and \(J_{iS}\) the set of evaluation times in that stage for engine \(i\). The error for fit \(k\) is \(e_{itk}=\hat r_{itk}-r_{it}\). With \(K\) independent fits, the mean absolute error for stage \(S\) is
\begin{equation}\label{eq:A6}
\operatorname{MAE}_S=
\frac{1}{|\mathcal I_S|}\sum_{i\in\mathcal I_S}
\frac{1}{|J_{iS}|}\sum_{t\in J_{iS}}
\frac{1}{K}\sum_{k=1}^{K}|e_{itk}|.
\end{equation}

For the average over fits in this expression, we used three independent initializations of the proposed method. For the complete pipeline, the relative reduction in error is \(100(\mathrm{MAE}_{\mathrm{base}}-\mathrm{MAE}_{\mathrm{pipeline}})/\mathrm{MAE}_{\mathrm{base}}\). Mean bias, the mean positive part of the error \(\max(e_{itk},0)\), and the fraction of overpredictions exceeding 10 cycles or flights also weight engines equally. The ratio in Figure~\ref{fig:motivation}a divides the mean positive part of the error by the mean true RUL in each life stage, with equal weights for the same N-CMAPSS paths in both quantities. For weighted absolute percentage error (WAPE), we divide the sum of absolute errors by the sum of true remaining counts in the evaluation window for each engine, then average the resulting percentages equally across engines. Engines with a summed true remaining count of zero are excluded from WAPE. Percentage errors at individual observations are undefined when the true remaining count is zero~\cite{ref31}. The primary evaluation therefore reports absolute errors in the original units. In the C-MAPSS benchmarks, we also computed the RMSE and PHM score at the final observation of each engine. The PHM score assigns larger penalties to overprediction~\cite{ref24,ref26}.

Using the same engine weighting, we quantified each direction’s contribution to MAE in Section~\ref{sec:5.1} by averaging the magnitudes of positive and negative errors separately. Observations with no error in the corresponding direction contributed zero. To decompose whole-life MAE by life stage in Section~\ref{sec:5.4}, we divided the sum of each engine's absolute errors in a stage by its total number of evaluated observations and averaged across independent fits and engines. The three stage contributions sum to the whole-life MAE.

The main results report root mean squared error (RMSE) alongside MAE to show performance under a metric that is more sensitive to large errors. For each fit, we averaged squared errors within each engine and stage, then averaged these values equally across engines and took their square root. We finally averaged RMSE across independent fits. For paired MAE differences on the same engines, we report the mean ± sample standard deviation across engines. The standard deviation describes variation in those differences between engines. To assess the direction of the mean difference, we drew 10,000 bootstrap samples of the original size by sampling evaluation engines with replacement~\cite{ref30}. Each resampled engine retained all its observations and errors from all initializations. For each bootstrap sample, we computed the paired MAE difference in the direction specified for that comparison and used the 2.5th and 97.5th percentiles as the 95\% interval. An interval that includes zero leaves the direction of the mean difference uncertain. These intervals describe uncertainty from sampling evaluation engines, conditional on the splits and fitted models for each comparison.

To assess accuracy retention, we computed \(\mathrm{MAE}_{\mathrm{pipeline}}-1.05\,\mathrm{MAE}_{\mathrm{base}}\) in each paired engine resample. The criterion was met when the 95th percentile was at most zero. Figure~\ref{fig:reference} and Table~\ref{tab:reference} express the FD004 comparison as the relative MAE change \(100(\mathrm{MAE}_{\mathrm{pipeline}}/\mathrm{MAE}_{\mathrm{base}}-1)\). We calculated this percentage on the evaluated engines for the point estimate and used its 95th percentile across the 10,000 paired engine resamples as the one-sided upper bound. This comparison with the reference trajectory MLP covers the last 10\% and midlife on both FD004 splits.

\FloatBarrier

\section{Implementation of Prior Methods}\label{sec:C}

To compare complete prediction pipelines, we matched training engines, test engines, and prediction times. We scored their forecasts against the same uncapped RUL values. Each method retained its own sampling, input transformations, and training procedure and used observations available by each prediction time (Table~\ref{tab:implementations}). We averaged performance metrics over three independent fits of DAST, CHARM-24, and the TAPER pipeline. The methods of Bajarūnas et al. and CiRNN were fitted once per method and split. The methods of Wang et al. and Viale et al. give deterministic predictions for a fixed training set and configuration.

\begin{table}[!htb]
\caption{Inputs and training settings for the implementation of prior methods.\label{tab:implementations}}
\begin{wideblock}
\centering\fontsize{9.5}{11.5}\selectfont
\setlength{\tabcolsep}{0pt}
\renewcommand{\arraystretch}{1.15}
\begin{tabular}{J{.182\linewidth}@{\hspace{.018\linewidth}}J{.324\linewidth}@{\hspace{.018\linewidth}}J{.458\linewidth}}
\toprule
\textbf{Method} & \textbf{Inputs and forecast} & \textbf{Implementation settings} \\
\midrule
Zhang et al., DAST~\cite{ref5} & Uses 14 sensors over the most recent 60 cycles, together with window slopes and means. The decoder combines sensor-axis and time-axis encoder outputs. & Sensor-wise minima and maxima were estimated across all loads in the benchmark training engines. Spline interpolation used the observed portion of shorter test records. The model was trained for 100 epochs with a 125-cycle target cap, a batch size of 256, Rectified Adam, and RMSE loss. \\
\addlinespace[.25em]
Su et al., \mbox{CHARM-24}~\cite{ref50} & Uses the last 64 s of the current flight and up to 24 earlier flights from the same engine. Up to four condition-matched windows per prior flight provide estimates of sensor levels and rates of change. & Uses 14 sensors and four operating variables at 1 Hz, causal convolutions, and weighted ridge regression on differences in operating conditions and elapsed time. Each training engine provided a pool of 4,096 endpoints and contributed 16 endpoints per update. Adam ran for 10,240 updates at a learning rate of 0.0003. \\
\addlinespace[.25em]
Bajarūnas~\cite{ref4} & Learns a convolutional autoencoder with a constraint on the correlation between time and the health index. The supervised regressor takes sensor values, operating conditions, elapsed cycles or flights, and the health index. & Uses configuration C from the authors’ code. The regressor receives up to 50 cycles in C-MAPSS or the final 50 samples of the current flight in N-CMAPSS. The N-CMAPSS health index uses all 96 current-flight samples. Training duration was selected using only training engines. \\
\addlinespace[.25em]
Wang et al.~\cite{ref3} & Fits load-specific linear health indices from seven sensors and compares their histories with exponential curves from training engines. & Fitted separately to FD002 and FD004. The smoothing window and minimum candidate count were both 5. Predictions retained the original 135-cycle cap. \\
\addlinespace[.25em]
Dutta Baruah and Muñoz Organero, CiRNN~\cite{ref9} & A recurrent predictor uses quadratic functions of the three operating settings to modulate the weights applied to the sensor inputs. & Six operating regimes were fitted from the operating settings of the training engines. The sensor window and hidden-layer width were 15 cycles and 20 units for FD002 and 10 cycles and 15 units for FD004. The network was trained for 100 epochs with RMSprop and a 125-cycle target cap. \\
\addlinespace[.25em]
Viale et al., kNNI–LSS~\cite{ref8} & Estimates RUL from neighbors in the same flight class with similar elapsed flight counts, then smooths the predicted end time. & Validation within the N-CMAPSS training set selected one neighbor, a ±20-flight tolerance, and a 12-flight smoothing window. The original study used 1 Hz records, a 54/36 split, one neighbor, a ±13-flight tolerance, and a 72-flight smoothing window. \\
\bottomrule
\end{tabular}
\end{wideblock}
\end{table}

For DAST, we followed the training settings in~\cite{ref5} and used the \href{https://github.com/Zzzsdu/DAST/tree/ed47c468447de3385092a85bf6bc62151302355a}{authors’ implementation} wherever the operations described in the paper differed from those in the code. Each encoder uses two blocks of width 64. Following the authors’ FD002 model, the decoder receives the two most recent observations and two window statistics. We used the same configuration for FD004. The output consists of an ELU activation and a linear layer. The decoder in the authors’ code attends to the entire observed window available at prediction time. The description and code also differ in their use of decoder masking and dropout. RAdam used a learning rate of 0.001. We used the weights from epoch 100 to keep test data out of epoch selection. The DAST adaptation for the FD004 within-dataset auxiliary evaluation uses the same model family with linear interpolation, uncapped training targets, and Smooth L1 loss.

To check the independently fitted DAST models against the original results~\cite{ref5}, we scored the final observation of every benchmark test engine against targets capped at 125 cycles, following the released code (Table~\ref{tab:dast-refit}). We restored forecasts to cycle units and averaged three independent fits. Zhang et al. averaged ten runs. The refits had higher RMSE and PHM08 than the reported results on both datasets, with the larger relative differences in PHM08. In Section~\ref{sec:5.1}, we scored the same DAST fits against uncapped targets on the benchmark test observations in the last 10\% of actual service life.

To compare the TAPER pipeline and independently fitted DAST under the same 125-cycle target rule, Table~\ref{tab:dast-cap} scores both methods at every benchmark test engine’s final observation. With each model’s raw forecasts, the pipeline had lower RMSE on FD002. DAST had a lower PHM08 score on FD002 and lower RMSE and PHM08 on FD004. In a separate scoring condition, we clipped both sets of forecasts to \([0,125]\) cycles and used the same capped targets. Under this shared clipping rule, the pipeline had lower RMSE and PHM08 on both datasets. Both conditions rescore the same forecasts from models fitted with their respective inputs, training targets, and losses.

Under the matched last-10\% scoring conditions for FD004 in Table~\ref{tab:benchmark}a, MAE across three independent fits was 6.459 ± 2.488 cycles for DAST and 1.658 ± 0.154 cycles for the TAPER pipeline. These standard deviations describe variation across fits.

We used the fixed 24-flight Euclidean CHARM as a comparator that retrieves sensor history under similar operating conditions~\cite{ref50}. It had the lowest overall RMSE among the seven configurations that Su et al. evaluated on DS07. Their study scored multiple observations within flights and also evaluated a predictor that switches between CHARM-24 and the current-state model using predicted RUL. The switch achieved lower RMSE on DS06 at recorded RUL of 30 cycles or less under that study's protocol. After fitting CHARM-24 and the TAPER pipeline on the same 56 distinct training paths, we matched their forecasts at 2,418 flight endpoints across 34 test paths (Table~\ref{tab:cohorts}). Table~\ref{tab:benchmark}b scores the 276 endpoints in the last 10\% of the recorded trajectories. CHARM-24 used the 1 Hz records available by each prediction time, and the TAPER pipeline used 96 samples per flight.

To evaluate sensitivity to the definition of late life, Table~\ref{tab:benchmark-cutoffs} rescores forecasts from the same Bajarūnas and TAPER pipeline fits as in Table~\ref{tab:benchmark}a–b over different terminal windows, using uncapped targets and no common output cap. To test sensitivity to a shared 100-flight endpoint bound on N-CMAPSS, we also clipped the forecasts from both fixed CHARM-24 and the TAPER pipeline to \([0,100-t]\) at elapsed flight count \(t\), leaving the evaluation times and RUL targets fixed (Tables~\ref{tab:gains} and \ref{tab:detailed-stages}).

To match the data used to fit the N-CMAPSS methods in Table~\ref{tab:benchmark}b, we fitted all prior methods on the same 56 distinct training paths. Bajarūnas used 20 epochs of health-index training and 28 epochs of regressor training. Bajarūnas et al.~\cite{ref4} used N-CMAPSS DS03 in their turbofan study. We applied the same architecture to C-MAPSS FD002 and FD004 for Table~\ref{tab:benchmark}a. The method of Viale et al. used flight-class information, one neighbor, an elapsed-flight tolerance of ±20, and a 12-flight smoothing window. For the within-dataset auxiliary evaluations, Table~\ref{tab:benchmark}c reports prior methods fitted on the same split. The N-CMAPSS auxiliary evaluation has no matched comparison with a method from prior work.

To test a forecast-level correction of overprediction, we calibrated the archived Bajarūnas forecasts in Table~\ref{tab:benchmark} using training engines only. Within each training split, we refitted the same Bajarūnas configuration in grouped folds and forecast the held-out training engines or distinct paths, using five folds on the C-MAPSS benchmarks and three folds otherwise. For an uncorrected forecast \(p\) at elapsed count \(t\), the weight \(w=\mathrm{clip}((0.20-p/(t+p))/0.10,0,1)\) follows the predicted-remaining-fraction rule of the end-time correction in Equation~\eqref{eq:5}. We fitted an offset \(a\ge 0\) and a proportion \(0\le b\le 1\) by least absolute deviations of \(p-w(a+bp)\) from the reference RUL at held-out training observations in the last 10\% of life, from the sixth observation onward and with equal weight per engine. The calibrated forecast is \(\max\{0,p-w(a+bp)\}\). The fitted offsets were zero, and the proportions were 0.144 and 0.401 for the FD002 and FD004 benchmarks, 0.503 for the N-CMAPSS benchmark, and 0.448 for the FD002 auxiliary evaluation. The correction uses only each forecast and its elapsed count, and the test reference RUL enters only scoring.

\begin{table}[!htb]
\caption{Reported DAST results~\cite{ref5} and DAST refits scored with the released 125-cycle target cap. The evaluation uses the final observation of every engine in the benchmark test. For the refits, RMSE is the mean ± standard deviation across three fits. Table~\ref{tab:phm08} uses uncapped test targets.\label{tab:dast-refit}}
\begin{wideblock}
\centering\fontsize{9.5}{11.5}\selectfont
\setlength{\tabcolsep}{0pt}\renewcommand{\arraystretch}{1.20}
\begin{tabular}{J{0.215\linewidth}K{0.144\linewidth}K{0.196\linewidth}K{0.247\linewidth}K{0.198\linewidth}}
\toprule
 & \multicolumn{2}{c}{\textbf{Reported in original study}} & \multicolumn{2}{c}{\textbf{Refits with cap 125}} \\
\cmidrule(lr){2-3}\cmidrule(lr){4-5}
\textbf{Dataset} & \textbf{RMSE} & \textbf{PHM08} & \textbf{RMSE} & \textbf{PHM08} \\
\midrule
FD002 & 15.25 & 924.96 & 18.82 ± 1.68 & 1,605.69 \\
FD004 & 18.36 & 1,490.72 & 18.85 ± 1.45 & 2,456.02 \\
\bottomrule
\end{tabular}
\end{wideblock}
\end{table}

\begin{table}[!htb]
\caption{DAST and the TAPER pipeline on the C-MAPSS benchmark final observations with a 125-cycle target cap. The released DAST scoring rule caps only targets. The common output-cap analysis also caps both methods' forecasts at 125 cycles. Scores average three fits per method. Lower is better.\label{tab:dast-cap}}
\begin{wideblock}
\centering\fontsize{9.5}{11.5}\selectfont
\setlength{\tabcolsep}{0pt}\renewcommand{\arraystretch}{1.20}
\begin{tabular}{J{0.116\linewidth}J{0.234\linewidth}K{0.103\linewidth}@{\hspace{0.014\linewidth}}K{0.184\linewidth}K{0.150\linewidth}@{\hspace{0.014\linewidth}}K{0.185\linewidth}}
\toprule
 &  & \multicolumn{2}{c}{\textbf{RMSE (cycles)}} & \multicolumn{2}{c}{\textbf{PHM08}} \\
\cmidrule(lr){3-4}\cmidrule(lr){5-6}
\textbf{Dataset} & \textbf{125-cycle cap} & \textbf{DAST} & \textbf{TAPER pipeline} & \textbf{DAST} & \textbf{TAPER pipeline} \\
\midrule
FD002 & Targets only & 18.82 & 15.87 & 1,605.69 & 3,046.30 \\
FD002 & Targets and forecasts & 18.78 & 10.13 & 1,596.09 & 471.52 \\
\addlinespace[.34em]
FD004 & Targets only & 18.85 & 26.11 & 2,456.02 & 107,743.01 \\
FD004 & Targets and forecasts & 18.76 & 9.94 & 2,422.18 & 663.05 \\
\bottomrule
\end{tabular}
\end{wideblock}
\end{table}

\FloatBarrier

\section{Sensor projection tests}\label{sec:D}

\subsection{Terminal projections and fitting windows}\label{sec:D.1}

To assess how allocating coordinates to terminal state and change affects prediction, we compared four allocations of the same 20 sensor coordinates (Table~\ref{tab:terminal-axes}). All configurations used the same load-specific normalization and cross-load alignment, elapsed counts, and degradation score inputs. These inputs included the current and initial scores, their difference, and rates of change over the same intervals. The whole-life-only control fitted all 20 axes to the vector in Equation~\eqref{eq:2}. The next two configurations used 16 whole-life axes and four axes for either terminal state or terminal change. The fourth used 12 whole-life axes, four terminal-state axes, and four terminal-change axes. We fitted the shared MLP separately for each configuration, using matched initializations and evaluation observations (Appendix~\ref{sec:A.3}).

\begin{table}[!htb]
\caption{Last-10\% MAE with terminal state and change axes. The models use the same MLP architecture, degradation-score levels and rates, and elapsed counts. The total remains 20 axes. Each terminal axis set replaces four whole-life axes. The common scoring protocol applies no upper cap. C-MAPSS errors are in cycles and N-CMAPSS errors are in flights.\label{tab:terminal-axes}}
\begin{wideblock}
\centering\fontsize{9.5}{11.5}\selectfont
\setlength{\tabcolsep}{0pt}\renewcommand{\arraystretch}{1.20}
\begin{tabular}{J{0.220\linewidth}K{0.062\linewidth}@{\hspace{0.010\linewidth}}K{0.150\linewidth}K{0.170\linewidth}K{0.170\linewidth}K{0.218\linewidth}}
\toprule
\textbf{Test cohort} & \textbf{n} & \textbf{Whole-life PCA} & \textbf{Terminal state} & \textbf{Terminal change} & \textbf{Terminal state + change} \\
\midrule
FD002 benchmark & 54 & 1.724 & 1.670 & 1.831 & 1.707 \\
FD002 auxiliary & 52 & 1.854 & 1.819 & 1.877 & 1.860 \\
\addlinespace[.34em]
FD004 benchmark & 49 & 2.082 & 2.011 & 2.153 & 2.106 \\
FD004 auxiliary & 50 & 2.087 & 2.014 & 2.005 & 2.069 \\
\addlinespace[.34em]
N-CMAPSS benchmark & 34 & 5.280 & 3.469 & 2.551 & 3.496 \\
N-CMAPSS auxiliary & 14 & 3.106 & 2.933 & 2.741 & 2.618 \\
\bottomrule
\end{tabular}
\end{wideblock}
\end{table}

Among these allocations, 16 whole-life axes and four terminal-change axes gave the lowest late-life error on the N-CMAPSS benchmark. Using both terminal blocks gave the lowest error in the N-CMAPSS auxiliary evaluation. On the FD004 benchmark, the configuration with both blocks had a higher MAE than the 20-axis whole-life control (2.106 vs. 2.082 cycles).

\begin{figure}[!t]
\begin{wideblock}
\centering
\includegraphics[width=\linewidth]{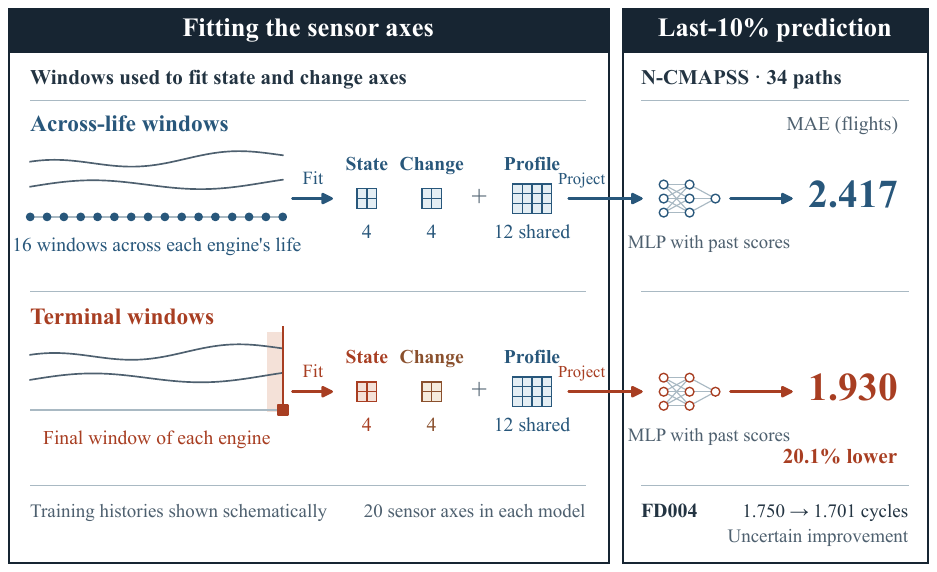}
\end{wideblock}
\caption{Late-life MAE by training window for state and change projections. Within each benchmark, the comparison holds the 12 whole-life axes, the past degradation scores, and the MLP architecture fixed. It refits the MLP after fitting the state and change axes using across-life windows or terminal windows. Scoring uses no upper prediction cap.\label{fig:windows}}
\end{figure}

To isolate the effect of fitting near the endpoint, we retained the state and change blocks and varied the windows used to fit their axes (Figure~\ref{fig:windows}). We evaluated the two conditions on the FD004 and N-CMAPSS benchmarks. In the terminal-window condition, we computed the mean state and mean recent change from one window ending at the last observation of each training engine. In the across-life window condition, we used the same calculations at 16 evenly spaced locations from the sixth to the last observation, including the terminal window. Both conditions used a window length of two flights and a change lag of six flights for N-CMAPSS, and a window length of five cycles and a change lag of 16 cycles for FD004. The two conditions used the same input standardization and projection centers and fitted their axes and eigenvalue-based scales separately. Each training engine had equal total weight.

Across the two fitting-window conditions, we held the sensor and operating records, 12 whole-life axes, elapsed counts, and degradation score history fixed. For each dataset, we refitted its MLP with past degradation scores from Table~\ref{tab:matched-mlps}a using the same loss, training budget, and three initializations. Figure~\ref{fig:windows} and Table~\ref{tab:fitting-windows} use the score levels at four past times. The allocation comparison in Table~\ref{tab:terminal-axes} uses rates of change over those intervals. For each engine, we averaged absolute errors across its evaluation times and the three initializations. We scored both conditions without an upper prediction cap and assessed paired differences using the engine-level resampling in Section~\ref{sec:4.3}.

Fitting the state and change axes using terminal windows reduced late-life MAE from 2.417 to 1.930 flights on the N-CMAPSS benchmark, a paired reduction of 0.487 flights with a 95\% interval of 0.204 to 0.832. On FD004, the decline from 1.750 to 1.701 cycles had a 95\% interval that included zero (Tables~\ref{tab:fitting-windows}–\ref{tab:paired-intervals}). Table~\ref{tab:fitting-windows} therefore assesses the fitting windows within the same 12/4/4 structure, while Table~\ref{tab:matched-mlps}a compares the complete 20-dimensional representations.

\begin{table}[!htb]
\caption{Benchmark MAE by training window used to fit the state and change axes. Both conditions used 12 whole-life axes, four state axes, and four change axes. Positive gains favor terminal windows. The common scoring protocol applies no upper cap. Paired MAE differences are reported as mean ± standard deviation across engines. C-MAPSS errors are in cycles and N-CMAPSS errors are in flights.\label{tab:fitting-windows}}
\begin{wideblock}
\centering\fontsize{9.5}{11.5}\selectfont
\setlength{\tabcolsep}{0pt}\renewcommand{\arraystretch}{1.20}
\begin{tabular}{J{0.217\linewidth}K{0.159\linewidth}K{0.079\linewidth}K{0.179\linewidth}K{0.179\linewidth}K{0.187\linewidth}}
\toprule
\textbf{Test cohort} & \textbf{Life stage} & \textbf{n} & \textbf{Across-life windows} & \textbf{Terminal windows} & \textbf{MAE gain} \\
\midrule
N-CMAPSS benchmark & Last 10\% & 34 & 2.417 & 1.930 & 0.487 ± 0.978 \\
N-CMAPSS benchmark & Midlife & 34 & 5.500 & 5.145 & 0.355 ± 1.458 \\
N-CMAPSS benchmark & Early life & 34 & 10.078 & 9.911 & 0.167 ± 1.618 \\
N-CMAPSS benchmark & Overall & 34 & 7.220 & 6.936 & 0.285 ± 1.239 \\
\addlinespace[.34em]
FD004 benchmark & Last 10\% & 49 & 1.750 & 1.701 & 0.049 ± 0.327 \\
FD004 benchmark & Midlife & 124 & 7.771 & 7.625 & 0.145 ± 1.395 \\
FD004 benchmark & Early life & 75 & 24.095 & 24.805 & \ensuremath{-}0.709 ± 3.070 \\
FD004 benchmark & Overall & 248 & 11.518 & 11.650 & \ensuremath{-}0.132 ± 1.990 \\
\bottomrule
\end{tabular}
\end{wideblock}
\end{table}

To test the same fitting-window contrast with a linear predictor, we refitted ridge regression separately for each condition using the same sensor-input structure. We averaged state and change vectors over equally sized trailing windows. The across-life condition used 16 windows ending at evenly spaced observations from the sixth to the last observation, and the terminal condition used one window ending at the last observation. The across-life training samples provided the common sensor scales. The regressor took the elapsed count and its logarithm, 12 whole-life coordinates, four current-state coordinates, and four recent-change coordinates. Both conditions used the same engine and life-stage weights and a weighted squared-error objective with a regularization coefficient of 0.01. Switching to terminal windows changed benchmark last-10\% MAE from 6.441 to 6.420 cycles for FD002, from 11.216 to 11.201 cycles for FD004, and from 4.708 to 4.823 flights for N-CMAPSS.

To assess how much sensor variation the axes retained, we measured reconstruction error for the state and change vectors in each evaluation cohort. We aligned the origins of both projections with the mean of the across-life training samples and reconstructed each vector with four axes. For each engine, we divided the sum of squared reconstruction residuals by the sum of squares of the original vectors and then averaged the resulting ratios across engines. Switching to axes fitted on terminal windows decreased late-life reconstruction residuals for both vectors in FD002 and increased both residuals in FD004 and N-CMAPSS. On N-CMAPSS, with a shared origin, the residual fractions rose from 22.65\% to 28.48\% for the state and from 22.41\% to 29.10\% for the change. Using each projection's own training-sample mean as its origin gave residual fractions of 16.88\% and 16.76\%, respectively, for the terminal axes.

\begin{table}[!htb]
\caption{Engine-level 95\% bootstrap intervals for mean paired reductions in last-10\% MAE (Section~\ref{sec:4.3}). Both panels use the common scoring protocol without an upper cap. C-MAPSS errors are in cycles and N-CMAPSS errors are in flights.\label{tab:paired-intervals}}
\begin{wideblock}
\centering\fontsize{9.5}{11.5}\selectfont
\setlength{\tabcolsep}{0pt}\renewcommand{\arraystretch}{1.16}
\begin{minipage}[t]{1.00\linewidth}
\noindent\textbf{(a) Replacing the sensor representation with TAPER (Table~\ref{tab:matched-mlps}a)}\par\smallskip
\begin{tabular}{J{0.349\linewidth}K{0.181\linewidth}@{\hspace{0.010\linewidth}}K{0.163\linewidth}K{0.297\linewidth}}
\toprule
\textbf{Test cohort} & \textbf{n} & \textbf{Mean MAE gain} & \textbf{Bootstrap interval} \\
\midrule
FD002 benchmark & 54 & 0.136 & \ensuremath{-}0.027\textasciitilde{}0.303 \\
FD002 auxiliary & 52 & 0.003 & \ensuremath{-}0.093\textasciitilde{}0.098 \\
\addlinespace[.34em]
FD004 benchmark & 49 & 0.366 & 0.091\textasciitilde{}0.740 \\
FD004 auxiliary & 50 & \ensuremath{-}0.035 & \ensuremath{-}0.166\textasciitilde{}0.088 \\
\addlinespace[.34em]
N-CMAPSS benchmark & 34 & 1.100 & 0.317\textasciitilde{}2.044 \\
N-CMAPSS auxiliary & 14 & 0.388 & \ensuremath{-}0.394\textasciitilde{}1.212 \\
\bottomrule
\end{tabular}
\end{minipage}
\par\medskip
\begin{minipage}[t]{1.00\linewidth}
\noindent\textbf{(b) Fitting axes on terminal windows (Figure~\ref{fig:windows})}\par\smallskip
\begin{tabular}{J{0.349\linewidth}K{0.181\linewidth}@{\hspace{0.010\linewidth}}K{0.163\linewidth}K{0.297\linewidth}}
\toprule
\textbf{Test cohort} & \textbf{n} & \textbf{Mean MAE gain} & \textbf{Bootstrap interval} \\
\midrule
N-CMAPSS benchmark & 34 & 0.487 & 0.204\textasciitilde{}0.832 \\
FD004 benchmark & 49 & 0.049 & \ensuremath{-}0.037\textasciitilde{}0.141 \\
\bottomrule
\end{tabular}
\end{minipage}
\end{wideblock}
\end{table}

\FloatBarrier

\subsection{Sensor representation in matched MLPs}\label{sec:D.2}\suppressfloats[t]

\begin{figure}[t]
\begin{wideblock}
\centering
\includegraphics[width=\linewidth]{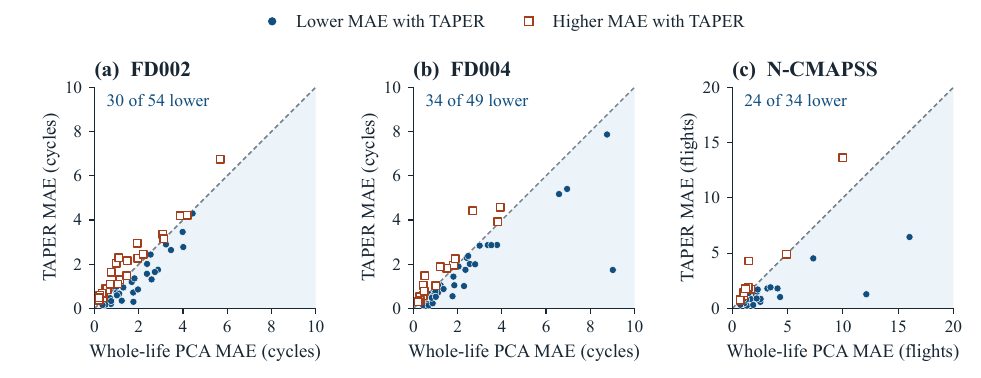}
\end{wideblock}
\caption{Engine-level MAE of MLPs with whole-life PCA or TAPER. Within each panel, we refit the MLP for each representation with the architecture, source records, and past degradation scores held fixed. A point pairs last-10\% MAEs for one benchmark test engine in (\textbf{a}) FD002 and (\textbf{b}) FD004, in cycles, or one path in (\textbf{c}) N-CMAPSS, in flights. Points below the diagonal favor TAPER.\label{fig:paired-errors}}
\end{figure}

To test the representation swap with past degradation scores as MLP inputs, we compared 20 whole-life PCA coordinates with 20 TAPER coordinates using the same load-preprocessed records, elapsed counts, and score inputs within each cohort (Table~\ref{tab:matched-mlps}a and Appendix~\ref{sec:B.2}). In FD002 and N-CMAPSS, the MLP used the final pipeline's endpoint-based architecture with past score levels in place of rates. In FD004, a separate MLP added its scaled output to the current trajectory-based score and used an auxiliary endpoint loss. In the benchmarks, late-life MAE fell from 2.067 to 1.701 cycles on FD004 (17.7\%) and from 3.031 to 1.930 flights on N-CMAPSS (36.3\%). The 95\% intervals included zero in the FD002 benchmark and all three auxiliary evaluations (Table~\ref{tab:paired-intervals}a). The MLP with TAPER yielded lower late-life error for 30 of 54 FD002 engines, 34 of 49 FD004 engines, and 24 of 34 N-CMAPSS paths in the benchmarks (Figure~\ref{fig:paired-errors}).

\begin{table}[!b]
\caption{Late-life error of MLPs with 20 whole-life PCA or TAPER coordinates. Each panel uses the same records, MLP architecture, and training settings for both models. The sensor records in (\textbf{a}) are normalized and aligned across loads. Those in (\textbf{b}) are normalized by load. Scoring uses no upper prediction cap. Positive gains favor TAPER. Panel (\textbf{b}) gives paired 95\% bootstrap intervals for MAE gains. Paired MAE differences are reported as mean ± standard deviation across engines. C-MAPSS errors are in cycles and N-CMAPSS errors are in flights.\label{tab:matched-mlps}}
\begin{wideblock}
\centering\fontsize{9.5}{11.5}\selectfont
\setlength{\tabcolsep}{0pt}\renewcommand{\arraystretch}{1.16}
\begin{minipage}[t]{1.00\linewidth}
\noindent\textbf{(a) MLP with past degradation scores}\par\smallskip
\begin{tabular}{J{0.254\linewidth}K{0.079\linewidth}K{0.111\linewidth}K{0.111\linewidth}K{0.111\linewidth}K{0.111\linewidth}K{0.223\linewidth}}
\toprule
 &  & \multicolumn{2}{c}{\textbf{MAE}} & \multicolumn{2}{c}{\textbf{RMSE}} &  \\
\cmidrule(lr){3-4}\cmidrule(lr){5-6}
\textbf{Test cohort} & \textbf{n} & \textbf{PCA} & \textbf{TAPER} & \textbf{PCA} & \textbf{TAPER} & \textbf{Paired MAE gain} \\
\midrule
FD002 benchmark & 54 & 1.706 & 1.570 & 2.172 & 2.087 & 0.136 ± 0.623 \\
FD002 auxiliary & 52 & 1.895 & 1.891 & 2.661 & 2.681 & 0.003 ± 0.355 \\
\addlinespace[.34em]
FD004 benchmark & 49 & 2.067 & 1.701 & 2.948 & 2.368 & 0.366 ± 1.173 \\
FD004 auxiliary & 50 & 2.021 & 2.057 & 2.819 & 2.865 & \ensuremath{-}0.035 ± 0.472 \\
\addlinespace[.34em]
N-CMAPSS benchmark & 34 & 3.031 & 1.930 & 4.999 & 3.360 & 1.100 ± 2.666 \\
N-CMAPSS auxiliary & 14 & 2.775 & 2.387 & 4.774 & 4.993 & 0.388 ± 1.573 \\
\bottomrule
\end{tabular}
\end{minipage}
\par\medskip
\begin{minipage}[t]{1.00\linewidth}
\noindent\textbf{(b) MLP with sensor coordinates and elapsed counts}\par\smallskip
\begin{tabular}{J{0.210\linewidth}K{0.062\linewidth}K{0.094\linewidth}K{0.094\linewidth}K{0.094\linewidth}K{0.094\linewidth}@{\hspace{0.012\linewidth}}K{0.176\linewidth}K{0.164\linewidth}}
\toprule
 &  & \multicolumn{2}{c}{\textbf{MAE}} & \multicolumn{2}{c}{\textbf{RMSE}} &  &  \\
\cmidrule(lr){3-4}\cmidrule(lr){5-6}
\textbf{Test cohort} & \textbf{n} & \textbf{PCA} & \textbf{TAPER} & \textbf{PCA} & \textbf{TAPER} & \textbf{Paired MAE gain} & \textbf{95\% interval} \\
\midrule
FD002 benchmark & 54 & 2.125 & 1.739 & 2.661 & 2.232 & 0.387 ± 1.452 & [0.016, 0.784] \\
FD002 auxiliary & 52 & 2.383 & 2.113 & 3.120 & 2.821 & 0.270 ± 1.097 & [\ensuremath{-}0.036, 0.551] \\
\addlinespace[.34em]
FD004 benchmark & 49 & 3.357 & 2.934 & 5.171 & 4.233 & 0.423 ± 2.322 & [\ensuremath{-}0.223, 1.076] \\
FD004 auxiliary & 50 & 3.011 & 2.592 & 4.349 & 3.600 & 0.418 ± 1.584 & [0.040, 0.903] \\
\addlinespace[.34em]
N-CMAPSS benchmark & 34 & 4.318 & 1.909 & 9.839 & 3.648 & 2.409 ± 7.564 & [0.520, 5.359] \\
N-CMAPSS auxiliary & 14 & 2.617 & 2.491 & 4.697 & 5.231 & 0.126 ± 1.651 & [\ensuremath{-}0.759, 0.911] \\
\bottomrule
\end{tabular}
\end{minipage}
\end{wideblock}
\end{table}

To examine the same representation contrast at earlier stages, we scored the whole-life PCA and TAPER models from Table~\ref{tab:matched-mlps}a, both using the MLP with past degradation scores. Benchmark MAE fell from 26.544 to 24.805 cycles in early life and from 8.463 to 7.625 cycles in midlife on FD004. For N-CMAPSS, the corresponding reductions were from 12.240 to 9.911 flights and from 7.867 to 5.145 flights. The corresponding auxiliary midlife means also decreased, with 95\% intervals that included zero.

To assess whether the representations distinguish engines of the same age with similar current degradation scores, we matched late-life observations from different engines by elapsed count and current score (Figure~\ref{fig:observations} and Appendix~\ref{sec:B.2}). For each engine, we held its own score history fixed when replacing whole-life PCA with TAPER. The MLP with TAPER estimated the RUL gap more accurately in 11 of 14 N-CMAPSS pairs. Mean absolute gap error fell from 4.694 to 2.358 flights, a paired reduction of 2.337 ± 4.104 flights with a 95\% interval of 0.456 to 4.576 flights. Gap error fell from 2.134 to 2.041 cycles across seven FD002 benchmark pairs and rose from 1.134 to 1.193 cycles across three FD004 benchmark pairs.

To test the representation swap without degradation scores, we compared whole-life PCA and TAPER using the MLP with sensor coordinates and elapsed counts and held load-specific normalization fixed. Switching to TAPER reduced late-life MAE from 2.125 to 1.739 cycles in the FD002 benchmark, from 3.011 to 2.592 cycles in the FD004 auxiliary evaluation, and from 4.318 to 1.909 flights in the N-CMAPSS benchmark (Table~\ref{tab:matched-mlps}b). The 95\% intervals in those evaluations excluded zero. They included zero in the FD002 auxiliary, FD004 benchmark, and N-CMAPSS auxiliary evaluations.

\FloatBarrier

\clearpage
\subsection{Load preprocessing with sensor coordinates and elapsed counts}\label{sec:D.3}

With TAPER coordinates and elapsed counts as MLP inputs, replacing global normalization with load-specific normalization lowered late-life MAE in all six cohorts, with 95\% intervals entirely above zero for the paired reductions (Table~\ref{tab:load-preprocessing}a). This comparison tests the use of load-specific reference values illustrated in Figure~\ref{fig:motivation}b.

With the same MLP, the ranking of TAPER and whole-life PCA varied with load preprocessing. On the FD004 benchmark, late-life MAEs for PCA and TAPER were 4.003 and 7.413 cycles under global normalization, 3.357 and 2.934 cycles under load-specific normalization, and 2.200 and 2.235 cycles with cross-load alignment added (Table~\ref{tab:load-preprocessing}b).

\begin{table}[H]
\caption{Late-life MAE after load-specific normalization and cross-load alignment. Each condition refits the same MLP with sensor coordinates and elapsed counts. In (\textbf{a}), positive gains favor the added preprocessing step, and brackets give paired 95\% bootstrap intervals. The common scoring protocol applies no upper cap. Paired MAE differences are reported as mean ± standard deviation across engines. C-MAPSS errors are in cycles and N-CMAPSS errors are in flights.\label{tab:load-preprocessing}}
\begin{wideblock}
\centering\fontsize{9.5}{11.5}\selectfont
\setlength{\tabcolsep}{0pt}\renewcommand{\arraystretch}{1.16}
\begin{minipage}[t]{1.00\linewidth}
\noindent\textbf{(a) Effect of load preprocessing with TAPER}\par\smallskip
\begin{tabular}{J{.202\linewidth}K{.075\linewidth}K{.123\linewidth}K{.245\linewidth}K{.075\linewidth}K{.280\linewidth}}
\toprule
 & \multicolumn{3}{c}{\textbf{Load-specific normalization}} & \multicolumn{2}{c}{\textbf{Cross-load alignment}} \\
\cmidrule(lr){2-4}\cmidrule(lr){5-6}
\textbf{Test cohort} & \textbf{Global} & \textbf{Load-specific} & \textbf{MAE gain} & \textbf{Aligned} & \textbf{MAE gain} \\
\midrule
FD002 benchmark & 5.382 & 1.739 & 3.643 ± 5.974 [2.151, 5.349] & 1.706 & 0.032 ± 1.197 [\ensuremath{-}0.298, 0.350] \\
FD002 auxiliary & 6.395 & 2.113 & 4.282 ± 3.417 [3.438, 5.247] & 1.933 & 0.181 ± 0.830 [\ensuremath{-}0.040, 0.402] \\
\addlinespace[.34em]
FD004 benchmark & 7.413 & 2.934 & 4.479 ± 8.938 [2.197, 7.146] & 2.235 & 0.699 ± 1.355 [0.352, 1.099] \\
FD004 auxiliary & 6.610 & 2.592 & 4.018 ± 3.076 [3.185, 4.891] & 2.126 & 0.467 ± 0.848 [0.225, 0.700] \\
\addlinespace[.34em]
N-CMAPSS benchmark & 3.484 & 1.909 & 1.575 ± 4.669 [0.332, 3.345] & 2.724 & \ensuremath{-}0.815 ± 2.900 [\ensuremath{-}1.921, \ensuremath{-}0.043] \\
N-CMAPSS auxiliary & 3.503 & 2.491 & 1.012 ± 1.699 [0.158, 1.859] & 2.491 & 0.000 ± 1.051 [\ensuremath{-}0.599, 0.453] \\
\bottomrule
\end{tabular}
\end{minipage}
\par\medskip
\begin{minipage}[t]{1.00\linewidth}
\noindent\textbf{(b) Whole-life PCA and TAPER under each preprocessing condition}\par\smallskip
\begin{tabular}{J{0.207\linewidth}K{0.148\linewidth}K{0.116\linewidth}K{0.148\linewidth}K{0.116\linewidth}K{0.148\linewidth}K{0.117\linewidth}}
\toprule
 & \multicolumn{2}{c}{\textbf{Global}} & \multicolumn{2}{c}{\textbf{Load-specific}} & \multicolumn{2}{c}{\textbf{Aligned across loads}} \\
\cmidrule(lr){2-3}\cmidrule(lr){4-5}\cmidrule(lr){6-7}
\textbf{Test cohort} & \textbf{Whole-life PCA} & \textbf{TAPER} & \textbf{Whole-life PCA} & \textbf{TAPER} & \textbf{Whole-life PCA} & \textbf{TAPER} \\
\midrule
FD002 benchmark & 3.538 & 5.382 & 2.125 & 1.739 & 1.832 & 1.706 \\
FD002 auxiliary & 3.337 & 6.395 & 2.383 & 2.113 & 1.934 & 1.933 \\
\addlinespace[.34em]
FD004 benchmark & 4.003 & 7.413 & 3.357 & 2.934 & 2.200 & 2.235 \\
FD004 auxiliary & 4.196 & 6.610 & 3.011 & 2.592 & 2.252 & 2.126 \\
\addlinespace[.34em]
N-CMAPSS benchmark & 3.347 & 3.484 & 4.318 & 1.909 & 4.074 & 2.724 \\
N-CMAPSS auxiliary & 2.827 & 3.503 & 2.617 & 2.491 & 3.165 & 2.491 \\
\bottomrule
\end{tabular}
\end{minipage}
\end{wideblock}
\end{table}

After load-specific normalization, cross-load alignment reduced sensor discrepancies between nearby observations under different loads by 22.5–31.9\% on the benchmarks (Appendix~\ref{sec:B.2}). Its effect on RUL error varied with the test cohort and life stage. With the same TAPER coordinate allocation and MLP architecture, late-life MAE fell from 2.934 to 2.235 cycles in the FD004 benchmark and from 2.592 to 2.126 cycles in the auxiliary evaluation. In N-CMAPSS, late-life MAE increased from 1.909 to 2.724 flights in the benchmark, and the auxiliary mean difference was less than 0.001 flights in magnitude. On FD002, midlife MAE fell from 9.150 to 7.038 cycles in the benchmark and from 8.595 to 7.121 cycles in the auxiliary evaluation. The 95\% intervals for the late-life difference included zero in both FD002 evaluations (Table~\ref{tab:load-preprocessing}a).

\FloatBarrier

\clearpage
\section{Degradation-score inputs}\label{sec:E}

To test which score inputs helped with fixed TAPER coordinates, we refitted the shared MLP whose scaled output is added to the weighted mean training RUL. Setting all score-derived inputs to zero (the current and initial scores, their difference, and their rates of change) increased FD002 midlife MAE from 6.555 to 7.038 cycles in the benchmark and from 6.869 to 7.121 cycles in the auxiliary evaluation (Table~\ref{tab:midlife-scores}). With current and initial scores retained, replacing past score levels with rates computed at the same observation times left the FD002 midlife difference uncertain and increased benchmark late-life MAE by 0.171 cycles on FD004 and 0.811 flights on N-CMAPSS (Tables~\ref{tab:late-scores}–\ref{tab:midlife-scores}).

To examine whether score rates add to the benefit of the sensor representation, we paired each representation with past scores and with rates and refitted the MLP in Table~\ref{tab:matched-mlps}a for each combination (Appendix~\ref{sec:B.2}). In the FD004 benchmark, late-life MAE with past scores and with rates was 2.067 and 2.103 cycles for whole-life PCA, and 1.701 and 1.671 cycles for TAPER. The paired gain from using rates with TAPER was 0.030 cycles with a 95\% interval of \ensuremath{-}0.082 to 0.147. In the N-CMAPSS benchmark, the final endpoint-based MLP with TAPER and rates achieved 2.056 flights. Refitting it with past scores gave 1.930 flights, a paired gain of 0.125 flights with a 95\% interval of \ensuremath{-}0.208 to 0.523. In both benchmarks, the representation swap lowered late-life MAE with past scores retained.

\begin{table}[!htb]
\caption{Last-10\% MAE of the MLP under different degradation-score inputs. Load normalization and alignment, TAPER, and elapsed cycles or flights were held fixed across refits. The final two conditions share current and initial scores. C-MAPSS errors are in cycles and N-CMAPSS errors are in flights.\label{tab:late-scores}}
\begin{wideblock}
\centering\fontsize{9.5}{11.5}\selectfont
\setlength{\tabcolsep}{0pt}\renewcommand{\arraystretch}{1.20}
\begin{tabular}{J{0.207\linewidth}K{0.128\linewidth}@{\hspace{0.015\linewidth}}K{0.134\linewidth}K{0.250\linewidth}K{0.266\linewidth}}
\toprule
 & \multicolumn{4}{c}{\textbf{Degradation-score inputs}} \\
\cmidrule(lr){2-5}
\textbf{Test cohort} & \textbf{No score} & \textbf{Current score} & \textbf{Current, initial,\linebreak and past scores} & \textbf{Current and initial\linebreak scores + rates} \\
\midrule
FD002 benchmark & 1.706 & 1.676 & 1.643 & 1.707 \\
FD002 auxiliary & 1.933 & 1.878 & 1.836 & 1.860 \\
\addlinespace[.34em]
FD004 benchmark & 2.235 & 2.061 & 1.934 & 2.106 \\
FD004 auxiliary & 2.126 & 2.059 & 2.010 & 2.069 \\
\addlinespace[.34em]
N-CMAPSS benchmark & 2.724 & 2.616 & 2.685 & 3.496 \\
N-CMAPSS auxiliary & 2.491 & 2.673 & 2.665 & 2.618 \\
\bottomrule
\end{tabular}
\end{wideblock}
\end{table}

\begin{table}[!htb]
\caption{Midlife MAE of the MLP under different degradation-score inputs. Load normalization and alignment, TAPER, and elapsed cycles or flights were held fixed across refits. The final two conditions share current and initial scores. C-MAPSS errors are in cycles and N-CMAPSS errors are in flights.\label{tab:midlife-scores}}
\begin{wideblock}
\centering\fontsize{9.5}{11.5}\selectfont
\setlength{\tabcolsep}{0pt}\renewcommand{\arraystretch}{1.20}
\begin{tabular}{J{0.207\linewidth}K{0.128\linewidth}@{\hspace{0.015\linewidth}}K{0.134\linewidth}K{0.250\linewidth}K{0.266\linewidth}}
\toprule
 & \multicolumn{4}{c}{\textbf{Degradation-score inputs}} \\
\cmidrule(lr){2-5}
\textbf{Test cohort} & \textbf{No score} & \textbf{Current score} & \textbf{Current, initial,\linebreak and past scores} & \textbf{Current and initial\linebreak scores + rates} \\
\midrule
FD002 benchmark & 7.038 & 6.933 & 6.671 & 6.555 \\
FD002 auxiliary & 7.121 & 7.100 & 6.832 & 6.869 \\
\addlinespace[.34em]
FD004 benchmark & 7.706 & 7.609 & 7.167 & 7.462 \\
FD004 auxiliary & 10.404 & 10.136 & 9.720 & 10.238 \\
\addlinespace[.34em]
N-CMAPSS benchmark & 5.421 & 5.343 & 6.484 & 6.866 \\
N-CMAPSS auxiliary & 5.910 & 5.967 & 5.064 & 5.010 \\
\bottomrule
\end{tabular}
\end{wideblock}
\end{table}

\FloatBarrier

\section{Selection sensitivity}\label{sec:F}

\subsection{Score and predictor selection}\label{sec:F.1}

\begin{table}[H]
\caption{Implementation settings and fitting procedures for each pipeline component.\label{tab:selection}}
\begin{wideblock}
\centering\fontsize{9.5}{11.5}\selectfont
\setlength{\tabcolsep}{0pt}\renewcommand{\arraystretch}{1.15}
\begin{tabular}{J{0.152\linewidth}@{\hspace{0.014\linewidth}}J{0.345\linewidth}@{\hspace{0.014\linewidth}}J{0.475\linewidth}}
\toprule
\textbf{Step} & \textbf{Settings} & \textbf{Selection and fitting data} \\
\midrule
Load processing & Candidate clusters, regression penalty, minimum standard deviation, and clipping range (Section~\ref{sec:3.2}) & Cluster counts and centers, regression coefficients, and transformations were fitted on each training split. \\
TAPER projection & 12/4/4 axes, window and lag fractions, minimum standard deviations and eigenvalues (Section~\ref{sec:3.3}) & Projection directions and scales were fitted on each training split. \\
Degradation score and regressor & Time constant search range, score scaling, loss, and hidden-layer widths (Sections~\ref{sec:3.4}–\ref{sec:3.5}) & Model architectures were fixed. Across three training-engine folds, the score was evaluated against actual RUL in late life \((|q_t-r_{it}|)\) and against zero at the endpoint \((|q_{T_i}|)\). The selected score determined the predictor. \\
End-time correction & Smoothing lags, error scaling, clipping ranges, and interpolation knots (Section~\ref{sec:3.5}) & Correction coefficients were fitted to out-of-fold predictions from the training engines. \\
Correction range & Predicted remaining-life fraction of 0.10–0.20 (Section~\ref{sec:3.5}) & The correction targets the last tenth of life. It has full weight at or below a predicted fraction of 0.10 and tapers to zero at 0.20. \\
\bottomrule
\end{tabular}
\end{wideblock}
\end{table}

Table~\ref{tab:selection} summarizes the fixed settings and the parameters fitted on each training split. Within each training split, we hashed each engine’s sensor and operating records from its first six observations. We sorted engines by hash and assigned them in rotation to three folds. For each held-out fold, we fitted the load processing and both score axes on the other two folds. We averaged score errors with equal weight per engine. In the benchmark training splits, the late-life errors for the endpoint-based and trajectory-based degradation scores were 3.037 and 3.198 cycles for FD002, 3.453 and 3.383 cycles for FD004, and 2.565 and 3.414 flights for N-CMAPSS, respectively. In FD004, the deviation from zero at the endpoint also decreased from 1.620 to 1.400 cycles, so we selected the trajectory-based score and predictor. A separate linear calibration of the score scale on the N-CMAPSS training split reversed the ranking on late-life score error, yielding 1.819 and 1.723 flights for the endpoint-based and trajectory-based scores, respectively. The selection rule also considers endpoint error.

To assess how the selection affected FD004 predictions, we changed the degradation score and predictor together while holding the source records fixed. With end-time correction disabled, the trajectory-based predictor reduced the benchmark midlife MAE from 8.489 to 7.022 cycles, a reduction of 1.466 cycles [0.612, 2.379]. The midlife reduction in the within-dataset auxiliary evaluation was 0.175 cycles [\ensuremath{-}0.236, 0.583]. In a separate selection comparison, we ranked the predictors by their final RUL errors on held-out training engines. This rule selected the trajectory-based predictor for the benchmark and the MLP with the endpoint-based degradation score for the within-dataset auxiliary evaluation. In the auxiliary evaluation, selection by prediction error yielded a last-10\% MAE of 2.056 cycles, compared with 1.964 cycles when the selection was based on the degradation score.

To test whether the predictor rankings held with a different set of evaluation engines, we applied the same selection rule on additional training and test splits. For the 50 additional FD004 test engines, the last-10\% MAE was 1.732 cycles with the MLP using the endpoint-based degradation score and 1.868 cycles with the selected trajectory-based approach. The reference trajectory MLP in Appendix~\ref{sec:F.2} yielded 1.827 cycles when refitted on this split. For the 52 additional FD002 engines, the selected MLP with the endpoint-based degradation score yielded 1.912 cycles and the fixed trajectory-based approach yielded 1.688 cycles. For the 11 additional N-CMAPSS paths, the respective MAEs were 1.882 and 2.306 flights. The additional splits and the within-dataset auxiliary evaluations shared 12 FD002 engines, 11 FD004 engines, and three N-CMAPSS paths. Errors are reported for the engines in each split.

\FloatBarrier

\subsection{Accuracy relative to the reference trajectory MLP}\label{sec:F.2}

To assess accuracy retention on FD004, we compared the TAPER pipeline with a separately fitted reference trajectory multilayer perceptron (MLP). The reference uses its own load-aligned sensor coordinates and degradation-score transform. Its 29 inputs comprise 12 whole-life, four terminal-state, and four terminal-change coordinates, together with nine features for degradation history and elapsed time. Both predictors use score changes at lags of 6, 16, 40, and 80 cycles. The reference uses a 48- and 32-unit encoder with endpoint and traversal-time heads. A 16-unit hidden layer reads the encoder output and eight features derived from the score trajectory. The reference estimates traversal times in cycles and adds a scaled regressor output to the current degradation score before clipping the forecast at zero. The output scale is 24 cycles on FD004 and 19 cycles for the FD002 reference in Table~\ref{tab:phm08}. We fitted it on the training engines of each split and used its forecasts without end-time correction.

\begin{figure}[!t]
\begin{wideblock}
\centering
\includegraphics[width=\linewidth]{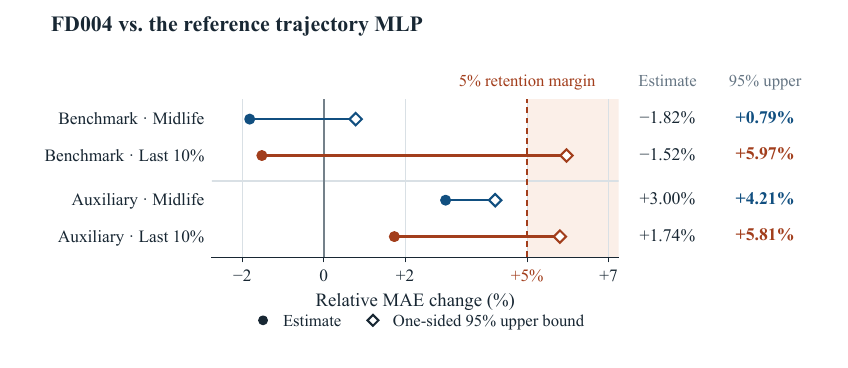}
\end{wideblock}
\caption{FD004 accuracy relative to the reference trajectory MLP. Positive changes favor the reference. Filled points show relative MAE changes at midlife and in the last 10\% of life. Open diamonds show one-sided 95\% upper bounds. The dashed line marks the 5\% accuracy-retention margin.\label{fig:reference}}
\end{figure}

Against this reference, the pipeline retained midlife accuracy within the 5\% margin in both evaluations (Figure~\ref{fig:reference} and Table~\ref{tab:reference}). Midlife MAE changed from 7.150 to 7.020 cycles in the benchmark and from 9.810 to 10.104 cycles in the auxiliary evaluation. The one-sided 95\% upper bounds on relative MAE change were 0.79\% and 4.21\%, respectively (Appendix~\ref{sec:B.3}).

In late life, the upper bounds exceeded the 5\% margin in both evaluations. MAE changed from 1.684 to 1.658 cycles in the benchmark and from 1.931 to 1.964 cycles in the auxiliary evaluation, with respective upper bounds of 5.97\% and 5.81\%. Mean early-life error increased in both evaluations.

\begin{table}[!htb]
\caption{FD004 accuracy relative to the reference trajectory MLP. Positive changes mean higher MAE for the TAPER pipeline. The one-sided 95\% upper bound is compared with the 5\% margin.\label{tab:reference}}
\begin{wideblock}
\centering\fontsize{9.5}{11.5}\selectfont
\setlength{\tabcolsep}{0pt}\renewcommand{\arraystretch}{1.20}
\begin{tabular}{J{0.108\linewidth}J{0.087\linewidth}K{0.041\linewidth}@{\hspace{0.018\linewidth}}K{0.222\linewidth}K{0.157\linewidth}@{\hspace{0.012\linewidth}}K{0.090\linewidth}@{\hspace{0.012\linewidth}}K{0.125\linewidth}@{\hspace{0.013\linewidth}}K{0.115\linewidth}}
\toprule
 &  &  & \multicolumn{2}{c}{\textbf{MAE (cycles)}} & \multicolumn{2}{c}{\textbf{Relative MAE change}} &  \\
\cmidrule(lr){4-5}\cmidrule(lr){6-7}
\textbf{Test split} & \textbf{Life stage} & \textbf{n} & \textbf{Reference trajectory MLP} & \textbf{TAPER pipeline} & \textbf{Estimate} & \textbf{Upper bound} & \textbf{5\% margin} \\
\midrule
Benchmark & Midlife & 124 & 7.150 & 7.020 & \ensuremath{-}1.82\% & 0.79\% & Met \\
Benchmark & Last 10\% & 49 & 1.684 & 1.658 & \ensuremath{-}1.52\% & 5.97\% & Not met \\
\addlinespace[.34em]
Auxiliary & Midlife & 50 & 9.810 & 10.104 & 3.00\% & 4.21\% & Met \\
Auxiliary & Last 10\% & 50 & 1.931 & 1.964 & 1.74\% & 5.81\% & Not met \\
\bottomrule
\end{tabular}
\end{wideblock}
\end{table}

\FloatBarrier

\section{Detailed benchmark results}\label{sec:G}

\subsection{Paired and stage-specific errors}\label{sec:G.1}

To describe overprediction by the TAPER pipeline in the last 10\% of life, we measured both the mean positive part of the error and the frequency of large positive errors. On FD004, the mean positive part was 1.081 cycles in the benchmark and 1.189 cycles in the within-dataset auxiliary evaluation. Figure~\ref{fig:exceedance} shows that no pipeline forecast exceeded actual RUL by more than 10 cycles in the FD002 and FD004 benchmarks. In the N-CMAPSS benchmark, the equally path-weighted frequency of overprediction by more than 10 flights was 4.03\%.

\begin{table}[!htb]
\caption{Paired late-life MAE gains from the benchmark comparison. A positive gain favors the TAPER pipeline. The 95\% interval uses paired engine resampling. The last column counts engines with lower MAE for the pipeline. Paired MAE differences are reported as mean ± standard deviation across engines. C-MAPSS errors are in cycles and N-CMAPSS errors are in flights.\label{tab:gains}}
\begin{wideblock}
\centering\fontsize{9.5}{11.5}\selectfont
\setlength{\tabcolsep}{0pt}\renewcommand{\arraystretch}{1.20}
\begin{tabular}{J{0.326\linewidth}K{0.056\linewidth}K{0.145\linewidth}K{0.150\linewidth}K{0.190\linewidth}@{\hspace{0.014\linewidth}}K{0.119\linewidth}}
\toprule
\textbf{Dataset and prior method} & \textbf{n} & \textbf{MAE gain (\%)} & \textbf{MAE gain} & \textbf{95\% interval} & \textbf{Engines improved} \\
\midrule
FD002, Bajarūnas & 54 & 47.5\% & 1.460 ± 2.865 & 0.716 to 2.233 & 37 \\
FD002, CiRNN & 54 & 80.6\% & 6.691 ± 7.589 & 4.754 to 8.753 & 46 \\
FD002, DAST & 54 & 60.5\% & 2.471 ± 1.892 & 1.975 to 2.974 & 49 \\
FD002, Wang & 54 & 69.0\% & 3.581 ± 4.337 & 2.493 to 4.775 & 44 \\
FD004, Bajarūnas & 49 & 69.2\% & 3.724 ± 4.793 & 2.433 to 5.102 & 37 \\
FD004, CiRNN & 49 & 81.3\% & 7.217 ± 8.920 & 4.938 to 9.889 & 41 \\
FD004, DAST & 49 & 74.3\% & 4.801 ± 3.647 & 3.782 to 5.795 & 46 \\
FD004, Wang & 49 & 73.5\% & 4.593 ± 4.864 & 3.281 to 6.019 & 40 \\
N-CMAPSS, Bajarūnas & 34 & 53.6\% & 2.374 ± 3.479 & 1.289 to 3.567 & 30 \\
N-CMAPSS, CHARM-24 & 34 & 70.7\% & 4.965 ± 7.985 & 2.596 to 7.789 & 31 \\
N-CMAPSS, Viale & 34 & 64.3\% & 3.698 ± 4.134 & 2.434 to 5.144 & 30 \\
N-CMAPSS, CHARM-24 (100-flight cap) & 34 & 62.8\% & 3.374 ± 5.297 & 1.821 to 5.292 & 31 \\
\bottomrule
\end{tabular}
\end{wideblock}
\end{table}

\begin{table}[!htb]
\caption{Error and PHM08 penalty at the final observation of every engine in the C-MAPSS benchmarks. True remaining lives are uncapped. MAE and RMSE are in cycles. PHM08 sums engine-level penalties and penalizes overestimation more than underestimation of the same magnitude.\label{tab:phm08}}
\begin{wideblock}
\centering\fontsize{9.5}{11.5}\selectfont
\setlength{\tabcolsep}{0pt}\renewcommand{\arraystretch}{1.20}
\begin{tabular}{J{0.300\linewidth}K{0.133\linewidth}K{0.088\linewidth}K{0.088\linewidth}K{0.108\linewidth}K{0.088\linewidth}K{0.088\linewidth}K{0.107\linewidth}}
\toprule
 &  & \multicolumn{3}{c}{\textbf{FD002 (n = 259)}} & \multicolumn{3}{c}{\textbf{FD004 (n = 248)}} \\
\cmidrule(lr){3-5}\cmidrule(lr){6-8}
\textbf{Method} & \textbf{Role} & \textbf{MAE} & \textbf{RMSE} & \textbf{PHM08} & \textbf{MAE} & \textbf{RMSE} & \textbf{PHM08} \\
\midrule
\textbf{TAPER pipeline} & This work & 12.003 & 19.671 & 3,566.5 & 11.315 & 19.846 & 9,340.3 \\
Reference trajectory MLP & Internal & 11.482 & 18.975 & 3,610.3 & 11.279 & 19.633 & 9,403.0 \\
\addlinespace[.34em]
Wang et al.~\cite{ref3} & Prior study & 16.333 & 22.963 & 3,381.3 & 22.089 & 31.047 & 15,789.4 \\
Bajarūnas~\cite{ref4} & Prior study & 17.576 & 25.522 & 15,938.5 & 23.897 & 33.593 & 617,299.5 \\
Zhang et al., DAST~\cite{ref5} & Prior study & 20.546 & 30.741 & 15,494.3 & 21.767 & 30.119 & 8,767.4 \\
CiRNN~\cite{ref9} & Prior study & 24.530 & 33.249 & 40,394.3 & 27.814 & 36.639 & 19,272.0 \\
\bottomrule
\end{tabular}
\end{wideblock}
\end{table}

\begin{table}[!htb]
\caption{MAE and RMSE by life stage for the uncalibrated reproductions in Table~\ref{tab:benchmark}a–b. Arrows show the change to the TAPER pipeline. The benchmark comparison uses no common upper cap. The N-CMAPSS CHARM-24 sensitivity analysis applies the age-based 100-flight prediction cap to both methods. C-MAPSS errors are in cycles and N-CMAPSS errors are in flights.\label{tab:detailed-stages}}
\begin{wideblock}
\centering\fontsize{9.5}{11.5}\selectfont
\setlength{\tabcolsep}{0pt}\renewcommand{\arraystretch}{1.16}
\begin{minipage}[t]{1.00\linewidth}
\noindent\textbf{(a) MAE}\par\smallskip
\begin{tabular}{J{0.261\linewidth}@{\hspace{0.009\linewidth}}K{0.173\linewidth}@{\hspace{0.012\linewidth}}K{0.173\linewidth}@{\hspace{0.012\linewidth}}K{0.173\linewidth}@{\hspace{0.012\linewidth}}K{0.175\linewidth}}
\toprule
\textbf{Dataset and method} & \textbf{Last 10\%} & \textbf{Midlife} & \textbf{Early life} & \textbf{Overall} \\
\midrule
FD002, Wang & 5.193 \ensuremath{\to} 1.612 & 12.735 \ensuremath{\to} 6.871 & 27.952 \ensuremath{\to} 25.202 & 16.333 \ensuremath{\to} 12.003 \\
FD002, CiRNN & 8.303 \ensuremath{\to} 1.612 & 22.265 \ensuremath{\to} 6.871 & 37.499 \ensuremath{\to} 25.202 & 24.530 \ensuremath{\to} 12.003 \\
FD002, DAST & 4.083 \ensuremath{\to} 1.612 & 14.229 \ensuremath{\to} 6.871 & 39.046 \ensuremath{\to} 25.202 & 20.546 \ensuremath{\to} 12.003 \\
FD002, Bajarūnas & 3.072 \ensuremath{\to} 1.612 & 14.171 \ensuremath{\to} 6.871 & 31.002 \ensuremath{\to} 25.202 & 17.576 \ensuremath{\to} 12.003 \\
\addlinespace[.34em]
FD004, Wang & 6.251 \ensuremath{\to} 1.658 & 22.145 \ensuremath{\to} 7.020 & 32.343 \ensuremath{\to} 24.726 & 22.089 \ensuremath{\to} 11.315 \\
FD004, CiRNN & 8.875 \ensuremath{\to} 1.658 & 25.368 \ensuremath{\to} 7.020 & 44.231 \ensuremath{\to} 24.726 & 27.814 \ensuremath{\to} 11.315 \\
FD004, DAST & 6.459 \ensuremath{\to} 1.658 & 19.137 \ensuremath{\to} 7.020 & 36.116 \ensuremath{\to} 24.726 & 21.767 \ensuremath{\to} 11.315 \\
FD004, Bajarūnas & 5.382 \ensuremath{\to} 1.658 & 21.169 \ensuremath{\to} 7.020 & 40.506 \ensuremath{\to} 24.726 & 23.897 \ensuremath{\to} 11.315 \\
\addlinespace[.34em]
N-CMAPSS, Viale & 5.753 \ensuremath{\to} 2.056 & 7.158 \ensuremath{\to} 5.510 & 7.566 \ensuremath{\to} 10.061 & 7.205 \ensuremath{\to} 7.173 \\
N-CMAPSS, CHARM-24 & 7.021 \ensuremath{\to} 2.056 & 7.944 \ensuremath{\to} 5.510 & 8.611 \ensuremath{\to} 10.061 & 8.124 \ensuremath{\to} 7.173 \\
N-CMAPSS, Bajarūnas & 4.429 \ensuremath{\to} 2.056 & 5.837 \ensuremath{\to} 5.510 & 8.257 \ensuremath{\to} 10.061 & 6.785 \ensuremath{\to} 7.173 \\
\addlinespace[.34em]
N-CMAPSS, CHARM-24 (cap) & 5.375 \ensuremath{\to} 2.001 & 7.074 \ensuremath{\to} 5.328 & 8.608 \ensuremath{\to} 9.773 & 7.573 \ensuremath{\to} 6.956 \\
\bottomrule
\end{tabular}
\end{minipage}
\par\medskip
\begin{minipage}[t]{1.00\linewidth}
\noindent\textbf{(b) RMSE}\par\smallskip
\begin{tabular}{J{0.261\linewidth}@{\hspace{0.009\linewidth}}K{0.173\linewidth}@{\hspace{0.012\linewidth}}K{0.173\linewidth}@{\hspace{0.012\linewidth}}K{0.173\linewidth}@{\hspace{0.012\linewidth}}K{0.175\linewidth}}
\toprule
\textbf{Dataset and method} & \textbf{Last 10\%} & \textbf{Midlife} & \textbf{Early life} & \textbf{Overall} \\
\midrule
FD002, Wang & 6.752 \ensuremath{\to} 2.102 & 16.819 \ensuremath{\to} 9.785 & 33.879 \ensuremath{\to} 31.762 & 22.963 \ensuremath{\to} 19.671 \\
FD002, CiRNN & 10.982 \ensuremath{\to} 2.102 & 27.246 \ensuremath{\to} 9.785 & 46.827 \ensuremath{\to} 31.762 & 33.249 \ensuremath{\to} 19.671 \\
FD002, DAST & 5.291 \ensuremath{\to} 2.102 & 19.241 \ensuremath{\to} 9.785 & 47.644 \ensuremath{\to} 31.762 & 30.741 \ensuremath{\to} 19.671 \\
FD002, Bajarūnas & 4.135 \ensuremath{\to} 2.102 & 19.753 \ensuremath{\to} 9.785 & 37.254 \ensuremath{\to} 31.762 & 25.522 \ensuremath{\to} 19.671 \\
\addlinespace[.34em]
FD004, Wang & 7.790 \ensuremath{\to} 2.207 & 30.669 \ensuremath{\to} 12.689 & 39.906 \ensuremath{\to} 32.139 & 31.047 \ensuremath{\to} 19.846 \\
FD004, CiRNN & 12.587 \ensuremath{\to} 2.207 & 32.179 \ensuremath{\to} 12.689 & 51.218 \ensuremath{\to} 32.139 & 36.639 \ensuremath{\to} 19.846 \\
FD004, DAST & 8.036 \ensuremath{\to} 2.207 & 25.926 \ensuremath{\to} 12.689 & 42.889 \ensuremath{\to} 32.139 & 30.119 \ensuremath{\to} 19.846 \\
FD004, Bajarūnas & 6.985 \ensuremath{\to} 2.207 & 28.379 \ensuremath{\to} 12.689 & 48.663 \ensuremath{\to} 32.139 & 33.593 \ensuremath{\to} 19.846 \\
\addlinespace[.34em]
N-CMAPSS, Viale & 8.006 \ensuremath{\to} 3.521 & 8.701 \ensuremath{\to} 7.064 & 9.554 \ensuremath{\to} 11.911 & 9.052 \ensuremath{\to} 9.341 \\
N-CMAPSS, CHARM-24 & 12.261 \ensuremath{\to} 3.521 & 10.443 \ensuremath{\to} 7.064 & 10.762 \ensuremath{\to} 11.911 & 10.794 \ensuremath{\to} 9.341 \\
N-CMAPSS, Bajarūnas & 6.707 \ensuremath{\to} 3.521 & 7.610 \ensuremath{\to} 7.064 & 10.150 \ensuremath{\to} 11.911 & 8.785 \ensuremath{\to} 9.341 \\
\addlinespace[.34em]
N-CMAPSS, CHARM-24 (cap) & 9.173 \ensuremath{\to} 3.461 & 9.054 \ensuremath{\to} 6.816 & 10.759 \ensuremath{\to} 11.631 & 9.883 \ensuremath{\to} 9.094 \\
\bottomrule
\end{tabular}
\end{minipage}
\end{wideblock}
\end{table}

\clearpage
\subsection{Late-life cutoffs}\label{sec:G.2}

\begin{table}[!htb]
\caption{MAE sensitivity to the late-life cutoff on the benchmarks. The TAPER pipeline and uncalibrated Bajarūnas forecasts from Table~\ref{tab:benchmark}a–b are scored without a common upper cap. For N-CMAPSS, Bajarūnas was fit using 56 distinct training paths. Only the scoring window varies across the last 5\%, 10\%, 15\%, and 20\% of life. Reductions and gains use matched engines and times. Paired MAE differences are reported as mean ± standard deviation across engines. C-MAPSS errors are in cycles and N-CMAPSS errors are in flights.\label{tab:benchmark-cutoffs}}
\begin{wideblock}
\centering\fontsize{9.5}{11.5}\selectfont
\setlength{\tabcolsep}{0pt}\renewcommand{\arraystretch}{1.20}
\begin{tabular}{J{.120\linewidth}J{.178\linewidth}K{.071\linewidth}K{.047\linewidth}K{.131\linewidth}K{.159\linewidth}K{.137\linewidth}K{.157\linewidth}}
\toprule
 &  &  &  & \multicolumn{2}{c}{\textbf{Late-life MAE}} &  &  \\
\cmidrule(lr){5-6}
\textbf{Dataset} & \textbf{Prior method} & \textbf{Last} & \textbf{n} & \textbf{Prior method} & \textbf{TAPER pipeline} & \textbf{Reduction (\%)} & \textbf{MAE gain} \\
\midrule
FD002 & Bajarūnas~\cite{ref4} & 5\% & 19 & 3.841 & 1.667 & 56.6\% & 2.174 ± 3.147 \\
FD002 & Bajarūnas~\cite{ref4} & 10\% & 54 & 3.072 & 1.612 & 47.5\% & 1.460 ± 2.865 \\
FD002 & Bajarūnas~\cite{ref4} & 15\% & 64 & 3.492 & 1.793 & 48.6\% & 1.699 ± 3.181 \\
FD002 & Bajarūnas~\cite{ref4} & 20\% & 77 & 4.144 & 1.886 & 54.5\% & 2.258 ± 4.044 \\
\addlinespace[.34em]
FD004 & Bajarūnas~\cite{ref4} & 5\% & 14 & 3.354 & 1.556 & 53.6\% & 1.798 ± 2.385 \\
FD004 & Bajarūnas~\cite{ref4} & 10\% & 49 & 5.382 & 1.658 & 69.2\% & 3.724 ± 4.793 \\
FD004 & Bajarūnas~\cite{ref4} & 15\% & 65 & 6.056 & 1.792 & 70.4\% & 4.264 ± 5.666 \\
FD004 & Bajarūnas~\cite{ref4} & 20\% & 80 & 7.737 & 2.160 & 72.1\% & 5.578 ± 7.565 \\
\addlinespace[.34em]
N-CMAPSS & Bajarūnas~\cite{ref4} & 5\% & 34 & 4.561 & 1.805 & 60.4\% & 2.756 ± 3.503 \\
N-CMAPSS & Bajarūnas~\cite{ref4} & 10\% & 34 & 4.429 & 2.056 & 53.6\% & 2.374 ± 3.479 \\
N-CMAPSS & Bajarūnas~\cite{ref4} & 15\% & 34 & 4.457 & 2.352 & 47.2\% & 2.105 ± 3.347 \\
N-CMAPSS & Bajarūnas~\cite{ref4} & 20\% & 34 & 4.606 & 2.665 & 42.1\% & 1.941 ± 3.402 \\
\bottomrule
\end{tabular}
\end{wideblock}
\end{table}

\begin{table}[!htb]
\caption{MAE sensitivity to the late-life cutoff on the within-dataset auxiliary evaluations. The comparators from Table~\ref{tab:benchmark}c are uncalibrated Bajarūnas on FD002 and the DAST adaptation on FD004. Only the scoring window varies across the last 5\%, 10\%, 15\%, and 20\% of life. Reductions and gains use matched engines and times. Paired MAE differences are reported as mean ± standard deviation across engines. C-MAPSS errors are in cycles and N-CMAPSS errors are in flights.\label{tab:auxiliary-cutoffs}}
\begin{wideblock}
\centering\fontsize{9.5}{11.5}\selectfont
\setlength{\tabcolsep}{0pt}\renewcommand{\arraystretch}{1.20}
\begin{tabular}{J{.120\linewidth}J{.178\linewidth}K{.071\linewidth}K{.047\linewidth}K{.131\linewidth}K{.159\linewidth}K{.137\linewidth}K{.157\linewidth}}
\toprule
 &  &  &  & \multicolumn{2}{c}{\textbf{Late-life MAE}} &  &  \\
\cmidrule(lr){5-6}
\textbf{Dataset} & \textbf{Prior method} & \textbf{Last} & \textbf{n} & \textbf{Prior method} & \textbf{TAPER pipeline} & \textbf{Reduction (\%)} & \textbf{MAE gain} \\
\midrule
FD002 & Bajarūnas~\cite{ref4} & 5\% & 52 & 2.730 & 1.682 & 38.4\% & 1.047 ± 2.189 \\
FD002 & Bajarūnas~\cite{ref4} & 10\% & 52 & 3.087 & 1.829 & 40.8\% & 1.258 ± 2.033 \\
FD002 & Bajarūnas~\cite{ref4} & 15\% & 52 & 3.297 & 2.040 & 38.1\% & 1.257 ± 2.056 \\
FD002 & Bajarūnas~\cite{ref4} & 20\% & 52 & 3.833 & 2.310 & 39.7\% & 1.523 ± 2.164 \\
\addlinespace[.34em]
FD004 & DAST adaptation~\cite{ref5} & 5\% & 50 & 3.390 & 1.780 & 47.5\% & 1.610 ± 2.635 \\
FD004 & DAST adaptation~\cite{ref5} & 10\% & 50 & 5.529 & 1.964 & 64.5\% & 3.565 ± 3.931 \\
FD004 & DAST adaptation~\cite{ref5} & 15\% & 50 & 8.518 & 2.319 & 72.8\% & 6.200 ± 5.371 \\
FD004 & DAST adaptation~\cite{ref5} & 20\% & 50 & 11.353 & 2.796 & 75.4\% & 8.558 ± 7.200 \\
\bottomrule
\end{tabular}
\end{wideblock}
\end{table}

\FloatBarrier

\subsection{N-CMAPSS prediction cap}\label{sec:G.3}

Because some N-CMAPSS records ended at flight 100, we tested an upper bound of 100 flights on the predicted endpoint. We kept the evaluation times and the recorded RUL targets fixed. In the N-CMAPSS benchmark, the shared cap reduced late-life MAE from 7.021 to 5.375 flights for CHARM-24 and from 2.056 to 2.001 flights for the TAPER pipeline (Tables~\ref{tab:gains} and \ref{tab:detailed-stages}a). In the auxiliary evaluation, the cap reduced the TAPER pipeline's late-life MAE from 2.566 to 1.201 flights across all 14 paths and its overall MAE from 7.010 to 6.660 flights. The two paths whose records ended at flight 100 accounted for the late-life change. For the other 12 paths, late-life MAE was 1.103 flights in both conditions.

In the MLP fitting-window comparison, terminal windows had lower late-life MAE with or without the cap. Across the same 34 benchmark paths as in Figure~\ref{fig:windows}, capping both sets of forecasts gave 2.383 flights for across-life windows and 1.904 flights for terminal windows. Without the cap, the corresponding errors were 2.417 and 1.930 flights (Table~\ref{tab:fitting-windows}).

In the N-CMAPSS benchmark, the cap changed late-life MAE from 3.031 to 2.921 flights for whole-life PCA and from 1.930 to 1.904 flights for TAPER in the MLP with past degradation scores (Table~\ref{tab:matched-mlps}a). With the MLP using sensor coordinates and elapsed counts under load-specific normalization, the cap changed the respective MAEs from 4.318 to 3.672 and from 1.909 to 1.905 flights (Table~\ref{tab:matched-mlps}b). For the Appendix~\ref{sec:E} comparison in the auxiliary evaluation, replacing whole-life PCA and past scores with TAPER and score rates reduced MAE by 31.9\% with the cap and by 7.5\% without it. On the 12 paths that ended before flight 100, the two configurations had MAEs of 1.688 and 1.103 flights under both scoring conditions, a paired reduction of 0.585 flights [\ensuremath{-}0.019, 1.428].

To test sensitivity to a large individual gain, we also excluded the path with the largest improvement from each capped Appendix~\ref{sec:E} comparison of whole-life PCA with past scores and TAPER with score rates. The mean paired reduction was 0.613 flights on the benchmark and 0.257 flights on the auxiliary evaluation. Both resampling intervals included zero.

\FloatBarrier

\end{document}